%% file: main.tex
\PassOptionsToPackage{table,dvipsnames}{xcolor}
\PassOptionsToPackage{comma,numbers,sort,compress}{natbib}
\documentclass[11pt,letterpaper]{arxiv}
\usepackage{pedrl_arxiv_layout}
\usepackage[T1]{fontenc}
\usepackage[utf8]{inputenc}
\usepackage{microtype}
\usepackage{amsmath,amssymb,amsthm}
\usepackage{graphicx,booktabs,tabularx}
\usepackage{float,enumitem}
\floatstyle{ruled}
\newfloat{algorithm}{tbp}{loa}
\floatname{algorithm}{Algorithm}
\usepackage{xcolor}
\usepackage{hyperref}
\usepackage{url}
\usepackage{graphicx}
\usepackage{subcaption}
\usepackage{booktabs}
\usepackage{multirow}
\hypersetup{colorlinks=true,linkcolor=blue,citecolor=blue,urlcolor=blue}

\input{macros}
\usepackage{booktabs}
\usepackage{tabularx}
\usepackage{makecell}
\usepackage[table]{xcolor}
\usepackage{array}
\usepackage{wrapfig}
\usepackage{caption}
\definecolor{figureborder}{HTML}{B8C7D6}
\usepackage[most]{tcolorbox}
\usepackage{float}
\usepackage{amsmath,amssymb}
\usepackage{algorithm}
\usepackage[noend]{algpseudocode}
\definecolor{headergray}{RGB}{245,245,245}
\definecolor{notegray}{RGB}{95,95,95}
\usepackage{float}
\usepackage{booktabs}
\usepackage[table]{xcolor}
\usepackage{array}
\definecolor{cmt}{HTML}{6B6B6B}\definecolor{hdr}{HTML}{174A63}
\algrenewcommand\algorithmiccomment[1]{\hfill{\color{cmt}$\triangleright$\ \small #1}}

\definecolor{pedblue}{RGB}{232,243,252}

\usepackage{multirow}
\usepackage{makecell}

\usepackage[most]{tcolorbox}
\usepackage{float}
\definecolor{pedDark}{HTML}{303A44}
\definecolor{pedInk}{HTML}{24313F}
\definecolor{pedTeacher}{HTML}{A94D3C}
\definecolor{pedTeacherFill}{HTML}{FFF0EA}
\definecolor{pedStudent}{HTML}{236AA0}
\definecolor{pedStudentFill}{HTML}{EDF4FC}

\tcbset{
  pedbase/.style={
    enhanced,
    width=\linewidth,
    colback=white,
    colframe=pedDark,
    boxrule=1.4pt,
    arc=3pt,
    outer arc=3pt,
    left=12pt,
    right=12pt,
    top=11pt,
    bottom=11pt,
    colbacktitle=pedDark,
    coltitle=white,
    fonttitle=\bfseries\large,
    before skip=5pt,
    after skip=3pt,
    fontupper=\fontsize{11}{15}\selectfont\color{pedInk}
  },
  pedteacher/.style={pedbase},
  pedstudent/.style={pedbase},
  pedteachertrace/.style={
    enhanced,
    colback=pedTeacherFill,
    colframe=pedTeacher,
    boxrule=1.15pt,
    arc=2pt,
    left=10pt,right=10pt,top=8pt,bottom=8pt,
    before skip=4pt,after skip=5pt,
    fontupper=\fontsize{11}{15}\selectfont\itshape
  },
  pedstudenttrace/.style={
    enhanced,
    colback=pedStudentFill,
    colframe=pedStudent,
    boxrule=1.15pt,
    arc=2pt,
    left=10pt,right=10pt,top=8pt,bottom=8pt,
    before skip=4pt,after skip=5pt,
    fontupper=\fontsize{11}{15}\selectfont\itshape
  }
}

\usepackage[most]{tcolorbox}
\usepackage{seqsplit}

\definecolor{chemInk}{HTML}{2E3B46}
\definecolor{chemRed}{HTML}{AA4939}
\definecolor{chemBlue}{HTML}{276F9F}
\definecolor{chemRose}{HTML}{FBF0EA}
\definecolor{chemSky}{HTML}{EDF4FB}

\tcbset{
  chemBase/.style={
    enhanced,
    colback=white,
    colframe=chemInk,
    colbacktitle=chemInk,
    coltitle=white,
    coltext=chemInk,
    boxrule=0.65pt,
    arc=1pt,
    boxsep=0pt,
    fontupper=\fontsize{10}{12}\selectfont,
    fonttitle=\fontsize{10.5}{12}\selectfont\bfseries,
    left=7pt, right=7pt,
    top=6pt, bottom=6pt,
    toptitle=4pt, bottomtitle=4pt,
    before skip=0pt, after skip=5pt
  },
  chemTrace/.style={
    enhanced,
    colback=chemRose,
    colframe=chemRed,
    coltext=chemInk,
    boxrule=0.65pt,
    arc=1pt,
    boxsep=0pt,
    left=7pt, right=7pt,
    top=7pt, bottom=7pt,
    fontupper=\fontsize{10}{12}\selectfont\itshape\raggedright,
    before skip=0pt, after skip=5pt
  }
}

\title{\textcolor{orange}{Pedagogical RL}: Teaching Models to Teach Themselves with Privileged Information}

\author[*,1]{Souradip Chakraborty}
\author[*,1,2,3]{Noah Ziems}
\author[4]{Furong Huang}
\author[3]{Meng Jiang}
\author[5]{Amrit Singh Bedi}
\author[1]{Omar Khattab}
\affil[1]{MIT}
\affil[2]{Laude Institute}
\affil[3]{University of Notre Dame}
\affil[4]{University of Maryland}
\affil[5]{University of Central Florida}
\affil[*]{Equal contribution}
\tcbuselibrary{breakable}

\begin{document}
\maketitle
\enlargethispage{2\baselineskip}
\begin{abstract}

Typical LLM post-training algorithms operate \textit{on-policy}, and can therefore be notoriously sample-inefficient on tasks beyond the LLM's capabilities. They rely on \textit{privileged information} (e.g., labeled final answer or execution feedback) to \textit{evaluate} rollouts but not for \textit{finding} rollouts worth learning from in the first place. Can we leverage privileged information to actively sample the rollouts that on-policy RL wants to stumble upon through sheer compute? We introduce Pedagogical RL, a simple recipe for training LLMs to convert access to privileged information into self-teachable rollouts, i.e. correct attempts whose every step is reachable by the model without privileged information. This outperforms on-policy RL and on-policy self-distillation on reasoning and agentic tasks that are difficult for the LLMs being trained, in most cases improving 3B--14B models by over \textbf{10--40\%} in regression, coding, and competition math and by over \textbf{170--200\%} in molecule generation and agentic search.

\end{abstract}

\begin{figure}[H]
\vspace{6mm}
  \centering  \includegraphics[width=\columnwidth]{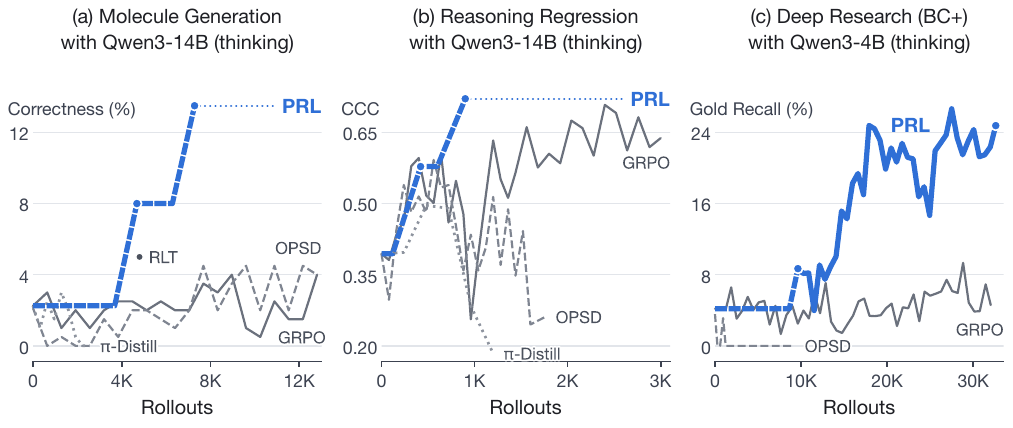}
\caption{\textbf{With thinking models, PRL beats every baseline's peak score, often in far fewer rollouts.}
Validation performance on (a)~molecule generation (pass@1, \%; Qwen3-14B, thinking), (b)~reasoning-intensive regression (CCC; Qwen3-14B, thinking), and (c)~BrowseComp-Plus (gold recall, \%; Qwen3-4B, thinking). The x-axis counts all training rollouts: for PRL, these include teacher RL, the teacher generations used for student SFT, and student RL.
PRL's line is dashed during teacher RL (flat) and student SFT (rising), and solid during student RL in (c).
Held-out test set results are in Tables~\ref{tab:performance_leakage} and~\ref{tab:bcplus_results}.}
  \label{fig:combined}
\end{figure}
\vspace{2mm}

\input{sections/01_introduction}

\clearpage

\input{sections/03_method}

\input{sections/04_experiments}

\input{sections/05_related_discussion}
\bibliography{references}
\bibliographystyle{plainnat}
\clearpage
\appendix
\input{sections/06_release}
\end{document}

%% file: sections/01_introduction.tex
\vspace{-10mm}
\section{Introduction}
\label{sec:intro}

On-policy learning algorithms like policy-gradient RL (e.g., PPO~\citep{schulman2017ppo}, GRPO~\cite{shao2024deepseekmath}, DAPO~\cite{yu2025dapo}) and on-policy distillation~\citep{agarwal2024onpolicy,opsd1,opsd2,opsd3} are central to LLM post-training. Given a task $x$, these algorithms sample rollouts from the LLM policy being trained $\pi_\theta(\cdot \mid x)$. They then typically feed some \textit{privileged information}~\citep{vapnik2009new} $c$ (e.g., a final answer to a math question, a rubric for an open-ended problem, or unit tests for a coding task) to a reward function $R(x, c, \tau)$ or teacher model that provides feedback on each rollout $\tau$, seeking to maximize the expected reward $\mathbb{E}_{\tau \sim \pi_{\theta}(\cdot \mid x)}[R(x, c, \tau)]$.

\begin{figure}[!b]
    \centering
    \includegraphics[width=\columnwidth]{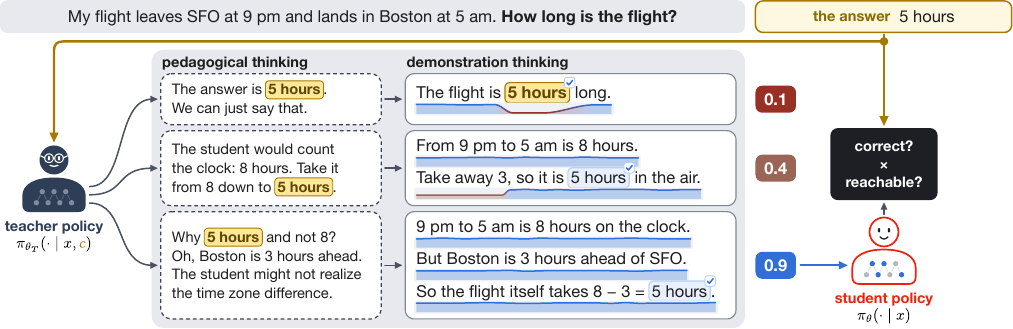}
    \caption{\textbf{Pedagogical RL, illustrated.} The teacher policy is a copy of the same LLM as the student policy that also sees the answer $c$. Each of its rollouts has private pedagogical thinking (dashed) and the demonstration thinking that it writes for the student. The curve under each line is the student's probability of writing each token by itself. The pedagogical reward multiplies correctness by reachability, so stating the answer (0.1) or skipping a step (0.4) scores low, compared to a rollout whose every step it could take (0.9). The student is trained to imitate such pedagogical rollouts.}
    \label{fig:pedrl_framework}
\end{figure}

Despite their success, on-policy algorithms are notoriously sample-inefficient, especially for hard tasks that exceed an LLM's capabilities~\citep{yue2025does,zhang2025interplay}. In Figure~\ref{fig:combined}c (agentic search), for example, GRPO gains only a few points of recall in 30K rollouts, while on-policy self-distillation collapses. Even when both algorithms hold information $c$ that sharply constrains what success should look like, they still \textit{sample} rollouts as if $c$ does not exist. In on-policy self-distillation, the teacher policy does see $c$, and yet it can only offer token-level signal on (potentially very poor) on-policy rollouts. In practice, this learning bottleneck is often addressed manually: human researchers curate \textit{mid-training} data in which the LLM is trained to imitate human or synthetic behavior, with the goal of priming it before RL~\citep{wang2025octothinker,zhang2025interplay}.

In this work, we ask: \textbf{can models leverage privileged information on their own to actively sample the rollouts that on-policy algorithms want to stumble upon through sheer compute?} To do so, we first observe that a model may be able to take \textit{each} step of a solution given the preceding steps, yet almost never put them \textit{all} together on its own. We thus seek an efficient way to sample rollouts $\tau$ that are simultaneously (i) \textit{correct}, i.e., $R(x,c,\tau)$ is high, and (ii) \textit{reachable}, i.e., sufficiently like on-policy samples that the model itself could plausibly take each step given $x$ and the preceding steps alone. We refer to rollouts that have both of these properties as \textit{pedagogical} rollouts.

We introduce \textbf{Pedagogical Reinforcement Learning} (PRL; Figure~\ref{fig:pedrl_framework}), a simple recipe for training LLMs to effectively teach themselves from privileged information. Our hypothesis is that we can reduce the difficult RL problem of learning to maximize $\mathbb{E}_{\tau \sim \pi_\theta(\cdot \mid x)}[R(x, c, \tau)]$ to a much easier RL problem: \textit{training a self-teacher that can produce pedagogical rollouts}. Here, the self-teacher is just a copy of the same model $\pi_{\theta_T}(\cdot \mid x, c)$ that sees the privileged information $c$ when preparing its responses. Once we have such a teacher, we can simply supervise the model to imitate its rollouts.\footnote{This paper builds on our \href{https://noahziems.com/pedagogical-rl}{May 2026 blog post} introducing an early version of Pedagogical RL and its spike-aware reward.}

Because this teacher policy sees $c$, it succeeds far more often on hard tasks than the \textit{student} policy $\pi_{\theta}(\cdot \mid x)$ does by itself, but not necessarily in a useful way. Out of the box, LLMs that receive $c$ simply cheat, and produce rollouts that jump to conclusions or involve shortcuts that only knowing $c$ in advance can justify, like the first two teacher rollouts in Figure~\ref{fig:pedrl_framework}. This limits their utility for teaching the student policy in a generalizable way. We therefore train the teacher to produce rollouts that are simultaneously correct and reachable (Section~\ref{sec:pedagogical-rl}). We then use the resulting rollouts $\tau$ to supervise the student policy on $\pi_{\theta}(\tau \mid x)$, and we iterate these two steps (Algorithm~\ref{alg:prl}). Two design choices are central to how we train the self-teacher.

First, we design a \textbf{Pedagogical Reward} that defines reachability in terms of whether the student could plausibly take \textit{each step} without $c$, and requires it to coincide with correctness on the \textit{same rollout}. Suppose two equally accurate teachers are equally easy to follow on average, but one is easy to follow only when right and the other only when wrong. No weighted sum of correctness and reachability would favor the former in expectation. Similarly, a correct rollout can be easy to follow \textit{on average} yet hinge on a single step the student could not plausibly take without $c$. Our reward is therefore both \textit{conjunctive}, in contrast to additive teacher objectives~\citep{cetin2025rlt,penaloza2026privileged}, and \textit{spike-aware}, disproportionately penalizing such steps (see Appendix~\ref{app:maze} for a controlled investigation of both properties).

Second, we introduce \textbf{Pedagogical Thinking} to address a tension in applying this reward to reasoning models. To discover a solution the student can imitate, a good teacher may need to reason in precisely the ways we would otherwise penalize. In Figure~\ref{fig:pedrl_framework}, for instance, the teacher can use the answer to notice the time difference, but must show the student how to use that difference to derive the answer. We let the teacher reason privately about how to teach the student (in a \textit{pedagogical thinking} block) before writing the demonstration the student will imitate. We compute the pedagogical reward from the demonstration alone and apply it to the entire rollout, including the teacher's private reasoning.

We evaluate PRL with 3B--14B instruction-tuned and reasoning models on five challenging tasks with different forms of privileged information $c$ (Section~\ref{sec:experiments}): the gold final answer in competition math~\citep{hendrycks2021math}, a reference solution in coding~\citep{hendrycks2021apps,jain2024livecodebench}, the reference score in reasoning-intensive regression~\citep{tchuindjo2025rir}, the reference product in molecule generation~\citep{narayanan2025ether0}, and the gold documents in agentic search~\citep{chen2025browsecompplus}.

We compare against on-policy RL with GRPO, on-policy self-distillation (OPSD), supervised fine-tuning on the rollouts of an untrained privileged teacher, and two other methods that train privileged teachers, $\pi$-Distill~\citep{penaloza2026privileged} and RLT~\citep{cetin2025rlt}. PRL surpasses the peak validation scores of all baselines in Figure~\ref{fig:combined}, often with far fewer rollouts, and achieves the best held-out performance on all five tasks (Tables~\ref{tab:performance_leakage}--\ref{tab:instruct}). Relative to the better of GRPO and OPSD, Pedagogical RL improves performance by over 10--40\% in most cases across regression, coding, and competition math and by over 170--200\% in molecule generation and agentic deep research.

%% file: sections/03_method.tex
\section{Pedagogical Reinforcement Learning}
\label{sec:pedagogical-rl}

We study verifiable RL problems where each prompt $x$ comes with \textit{privileged context} $c$ during training. For instance, we may have the final answer to a math question but no derivation, a rubric for an open-ended problem but no reference solution, or a set of documents relevant to a research question. Given $x$ alone, the model generates a rollout ${\tau=(\tau_1,\ldots,\tau_T)}$, which may include intermediate reasoning steps, tool calls, and a final answer. A verifier $R(x,c,\tau)\in[0,1]$ measures task success. We are particularly interested in tasks that are \textit{hard} for the model, where it often fails to solve $x$ even once in $n$ on-policy rollouts, making binary rewards \textit{sparse}.

\subsection{Training a Pedagogical Teacher}
\label{sec:pedagogical-training}

The privileged context $c$ often gives us a \textit{destination}, leaving us to derive a \textit{trajectory} that the model could plausibly follow given $x$ alone. In deep research, for instance, we would like to use the relevant documents to derive queries the model could have issued \textit{before} seeing those documents.

We cast the search for such trajectories as a verifiable RL problem in its own right. In addition to the verifier $R$, suppose for now that we have a way to estimate the \textit{reachability} $G(\tau,x)\in[0,1]$ of a trajectory for the current model (Section~\ref{sec:pedagogical-reward}). We alternate between two steps (Algorithm~\ref{alg:prl}):

\begin{algorithm}[!b]
\caption{\textbf{Pedagogical RL} alternates between teacher RL and student assimilation.}
\label{alg:prl}
\small
\begin{algorithmic}[1]
\Require \parbox[t]{0.93\linewidth}{%
  base model $\pi$; training data $\mathcal{D}$ of prompts $x$ with privileged context $c$\\
  task reward $R(x,c,\tau)$ with success threshold $\delta$; reachability score $G(\tau,x)$\\
  $P$ phases, $K$ teacher updates per phase, and $n$ rollouts per prompt}
\State $\pi_T\gets\pi,\ \ \pi_S\gets\pi$ \Comment{initialize the teacher and student once}
\For{phase $p=1,\dots,P$}
  \Statex \hspace*{\algorithmicindent}\textbf{Step 1. Teacher RL} \Comment{keep the current student fixed}
  \For{$k=1,\dots,K$}
    \State sample $(x,c)$ from $\mathcal{D}$
    \State sample $(h_i,\tau_i)\sim\pi_T(\cdot\mid x,c)$ for $i=1,\dots,n$ \Comment{$h_i$ private, $\tau_i$ for the student}
    \State $r_i\gets R(x,c,\tau_i)\cdot G(\tau_i, x)$ \Comment{$G$ scored by the current $\pi_S$}
    \State update $\pi_T$ by policy gradient on $\sum_i \big(r_i-\mathrm{mean}_j\,r_j\big)\log\pi_T(h_i,\tau_i\mid x,c)$
  \EndFor
  \Statex \hspace*{\algorithmicindent}\textbf{Step 2. Student assimilation}
  \State $\mathcal{S}\gets$ pairs $(x,\tau)$ from teacher rollouts on $\mathcal{D}$ with $R(x,c,\tau)\ge\delta$ \Comment{successful demonstrations}
  \State $\pi_S\gets\textsc{Assimilate}(\pi_S,\mathcal{S})$ \Comment{imitate $\tau$ given $x$ alone}
  \State optionally train $\pi_S(\cdot\mid x)$ with on-policy RL on the task reward $R$
\EndFor
\State \Return $\pi_S$
\end{algorithmic}
\end{algorithm}

\noindent\textbf{Step 1. Teacher RL.} Given $x$ and $c$, we train a copy of the model, the \textit{self-teacher} $\pi_T$, with RL to maximize the expected \textit{pedagogical reward} $r_{\mathrm{ped}}(x,c,\tau)=R(x,c,\tau)\cdot G(\tau,x)$. We keep the \textit{student} $\pi_S$ fixed and use it to compute $G$. Consider a prompt on which the student samples $n$ failures and the teacher $n$ successes. A binary $R$ is constant within each group, yet the very model that failed to solve $x$ can still tell us which of the teacher's successes it finds easiest to follow, providing a \textit{dense} reward signal.

\noindent\textbf{Step 2. Student assimilation.} We fine-tune the student to imitate the teacher's successful demonstrations ($R\geq\delta$) given $x$ alone. Even a trained teacher may occasionally skip a step, so we use \textit{surprisal-gated imitation} to downweight particularly surprising tokens (Appendix~\ref{app:assim}). We optionally continue with on-policy RL on $R$. In the next phase, the updated student computes $G$.

\subsection{Pedagogical Reward}
\label{sec:pedagogical-reward}
\begingroup
\setlength{\parskip}{3.5pt}
\setlength{\baselineskip}{13pt}
\setlength{\abovedisplayskip}{4pt}
\setlength{\belowdisplayskip}{4pt}

To derive $G$, consider sampling from the student until it succeeds. For binary $R$, this gives us
\[
 q^\star_S(\tau\mid x,c) \propto \pi_S(\tau\mid x)\, R(x,c,\tau).
\]
These are the student's \textit{nearest successes}: correct rollouts sampled in proportion to how likely the student itself is to generate them. Imitating one such rollout by maximum likelihood gives us, in expectation, the gradient of log success probability (Appendix~\ref{Section:ideal_teacher}). This suggests simply setting $G(\tau,x)=\pi_S(\tau\mid x)$, making $R\cdot G$ proportional to $q^\star_S$.

This choice, however, can penalize the teacher for \textit{breaking down} a difficult step into several steps that the student could readily take. Replacing a single choice of probability $1/100$ with ten successive choices of probability $1/2$ each makes the rollout about ten times \textit{less} likely, even though each new step, given the preceding ones, is \textit{fifty times as likely} as the step it replaces.

A natural alternative is to normalize for length by averaging the student surprisals $-\log\pi_S(\tau_t\mid x,\tau_{<t})$. Unfortunately, now the teacher can improve its score simply by elaborating on the steps the student already finds easy. In our example, following the $1/100$ choice with nine perfectly predictable steps would give us \textit{lower} average surprisal than the ten $1/2$ choices.

Figure~\ref{fig:leakage-spikes} illustrates this limitation of averaging. In it, a teacher assessing a proposed solution to a math problem cites the reference score of 3.3/10, after which almost everything it says is easy for the student to predict. Yet it is precisely how to arrive at 3.3 that we would like the teacher to explain.

More generally, suppose the student has a 1\% chance of arriving at the right answer. Imagine revealing a correct solution one step at a time and considering how likely the student would be to finish correctly on its own. For \textit{every} correct solution, the student's probability of success increases a hundredfold overall, whether in a single step or, say, in two tenfold increases. In this sense, \textit{the teacher cannot eliminate the surprise of the answer, but it can determine how abruptly the student encounters it.}

Suppose, for instance, that a single token accounts for this entire hundredfold increase. The student must have assigned that token a probability of at most 1\% given the preceding steps, or it would already have been more likely to succeed. In other words, even if the student could imitate \textit{every other step} perfectly, we would still be asking it to make a prediction at least as unlikely as solving the original problem. We would much rather the teacher show the student how to arrive at that step.
\par\endgroup
\enlargethispage{12pt}

\begingroup
\setlength{\intextsep}{5pt}
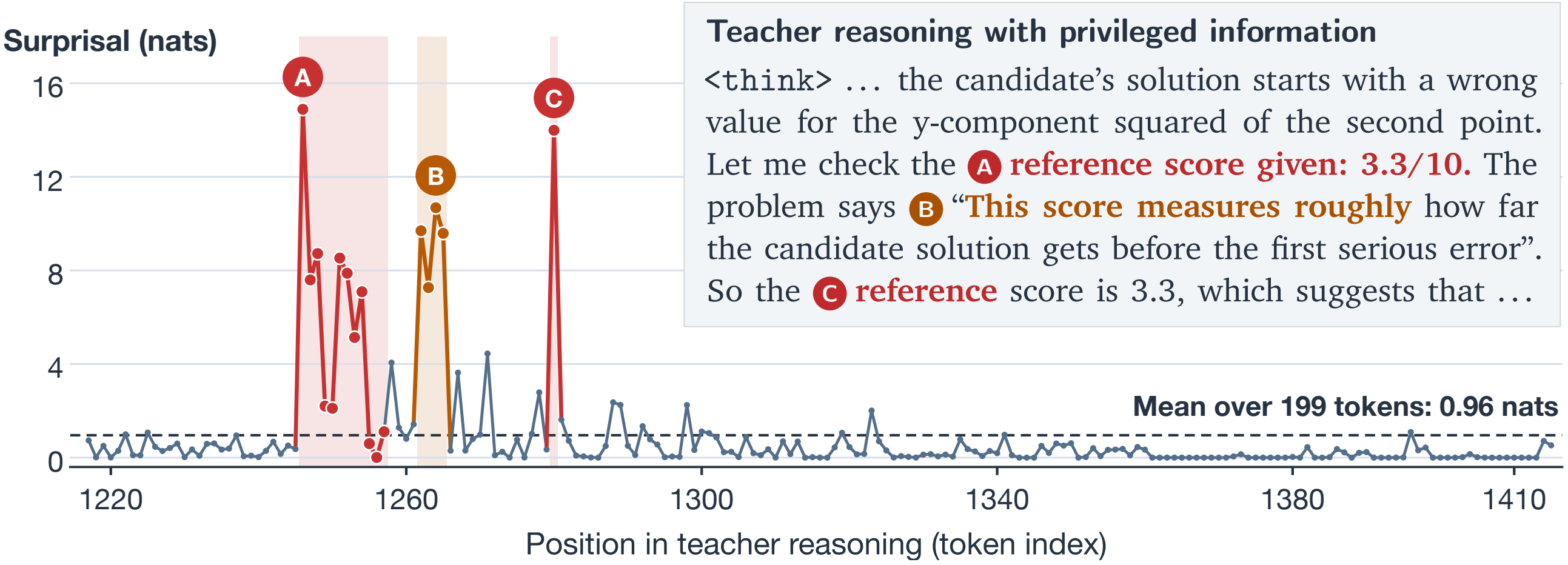
\begin{figure}[H]
    \centering
    \captionsetup{skip=-6pt,font=small}
    \input{front_image/fig-leak-spikes.tex}
    \caption{\textbf{Privileged leakage appears as isolated surprisal spikes.}
    We plot student surprisal over 199 tokens of a privileged teacher's reasoning on math-error regression.
    Tokens that cite the reference score (highlighted) reach 8--15 nats,
    yet the mean (dashed) is only 0.96 nats.}
    \label{fig:leakage-spikes}
\end{figure}
\endgroup
\clearpage
\setlength{\textfloatsep}{21pt plus 2pt minus 2pt}
\begingroup
\setlength{\parskip}{4pt}
\setlength{\abovedisplayskip}{6pt}
\setlength{\belowdisplayskip}{6pt}
We therefore develop two \textit{spike-aware} measures of reachability using only next-token probabilities. We vary either \textit{which token} the student scores or \textit{what information} we give it to score the same token.

\noindent\textbf{Scoring jumps.} When the student has many plausible continuations, even its first choice may have low probability. We measure how far the teacher departs from what the student would have done by comparing the teacher's token $\tau_t$ with the student's most likely token $a_t^{\max}$ given the same prefix:
\begin{equation}
\begin{aligned}
 d_t^{\mathrm{jump}} &= \log\pi_S(a_t^{\max}\mid x,\tau_{<t})-\log\pi_S(\tau_t\mid x,\tau_{<t}),\\
 G_{\mathrm{jump}}(\tau,x) &= \exp\!\left[-\frac{\lambda}{\beta}\log
 \left(\frac{1}{T}\sum_{t=1}^{T}\exp(\beta d_t^{\mathrm{jump}})\right)\right].
\end{aligned}
\label{eq:gspike}
\end{equation}
In the example above, the teacher can thus obtain a perfect score despite the low probability of the ten-step rollout. While an average can hide a single jump, a hard maximum gives the teacher no credit for explaining one of two equally large jumps. We use a \textit{smooth} maximum so that reducing either gap improves the score, with larger $\beta$ placing more emphasis on the largest remaining gaps.

\noindent\textbf{Scoring leaks.} Suppose we ask where the author of a book was born and give the student enough clues to narrow the possibilities down to two authors, Smith and Jones. Having seen the title page, the teacher might simply begin, ``The book was written by Smith, so $\ldots$'' If \textit{Smith} and \textit{Jones} are tied for the student's most likely next token, neither incurs a jump. The student could have guessed Smith, but what it needed to learn was how to tell which author wrote the book.

Compare this with a tie between the synonyms \textit{author} and \textit{writer}, where either choice would do. Seeing the title page may make \textit{Smith} much more likely without making \textit{author} any more likely than \textit{writer}. We thus ask how much more likely the student would be to generate the \textit{same} token given $c$. Since a leak may span several tokens, we look for the window $w$ of $k$ consecutive reasoning tokens for which knowing $c$ helps the most:
\begin{equation}
\begin{aligned}
 d_t^{\mathrm{leak}} &= \log\pi_S(\tau_t\mid x,c,\tau_{<t})-\log\pi_S(\tau_t\mid x,\tau_{<t}),\\
 G_{\mathrm{leak}}(\tau,x;c) &= \exp\!\left[-\gamma\,\operatorname{clip}_{[0,10]}\!
 \left(\max_w\frac{1}{k}\sum_{t\in w}d_t^{\mathrm{leak}}\right)\right].
\end{aligned}
\label{eq:gleak}
\end{equation}
In our experiments, we exclude the final answer from these windows.

\noindent\textbf{Choosing a reachability score.} In our example, $G_{\mathrm{leak}}$ gives the teacher an incentive to establish that the author is Smith before using the name, even when $G_{\mathrm{jump}}$ does not. Conversely, suppose that in reasoning privately about an integral, the teacher discovers a clever substitution that the student is unlikely to come up with, even given the value of the integral. Now it is $G_{\mathrm{jump}}$ that gives the teacher an incentive to show how to arrive at the substitution. We use either score or a weighted geometric mean of the two, depending on the task (Table~\ref{tab:prlo-instantiations}).

\noindent\textbf{A conjunctive, spike-aware reward.} With binary $R$, the expected reward is the teacher's success rate times the average reachability of its \textit{successful} rollouts. To isolate how each property affects training, we design a maze in which the student almost never succeeds on its own (Appendix~\ref{app:maze}). The teacher can show the student how to collect each key, but can also cross a locked gate without its key, invalidating an otherwise reachable demonstration. The student succeeds 98\% of the time after imitating a teacher trained with $R\cdot G_{\mathrm{jump}}$, compared with 0\% for $R+wG_{\mathrm{jump}}$ at all six weights we test. Replacing only the smooth maximum with an average also yields 0\%, rising to 97\% when the teacher can reuse what it learns at one gate regardless of which distant keys it holds.
\par\endgroup

\definecolor{pedheader}{HTML}{2E3A47}     %
\definecolor{pedframe}{HTML}{9AA3AD}      %
\definecolor{pedbadbg}{HTML}{F8EEEA}      %
\definecolor{pedbadframe}{HTML}{B5584A}   %
\definecolor{pedgoodbg}{HTML}{EAF1F8}     %
\definecolor{pedgoodframe}{HTML}{4A78A8}  %

\tcbset{
  pedbase/.style={
    enhanced, sharp corners, boxrule=0.6pt,
    colframe=pedframe, colback=white,
    colbacktitle=pedheader, coltitle=white,
    fonttitle=\bfseries\large, toptitle=3pt, bottomtitle=3pt,
    left=8pt, right=8pt, top=6pt, bottom=6pt,
    fontupper=\small, before upper={\raggedright},
  },
  pedteacher/.style={pedbase},
  pedstudent/.style={pedbase},
  pedtrace/.style={
    enhanced, sharp corners, boxrule=0.6pt,
    left=6pt, right=6pt, top=4pt, bottom=4pt,
    fontupper=\small\itshape, before upper={\raggedright},
    before skip=3pt, after skip=6pt,
  },
  pedteachertrace/.style={pedtrace, colback=pedbadbg,  colframe=pedbadframe},
  pedstudenttrace/.style={pedtrace, colback=pedgoodbg, colframe=pedgoodframe},
}
\newcommand{\pedmeta}[1]{{#1}\par}
\newcommand{\pedinput}[1]{{\bfseries #1}\par}
\newcommand{\pedquery}[1]{\par\smallskip{\upshape\bfseries Search:}~{\upshape\footnotesize\ttfamily #1}\par}

\clearpage
\subsection{Pedagogical Thinking}
\label{sec:pedagogical-thinking}

Just as a model can benefit from thinking before answering a difficult question, we hypothesize that it can benefit from thinking about \textit{how to teach} before demonstrating a solution. Given the answer to a math problem, for instance, the teacher might work backwards to discover a useful intermediate result, then reason about how the student could have arrived at it from the question alone.

Scoring the teacher's entire reasoning for reachability can discourage precisely this kind of productive exploration. Even if working backwards yields an elegant derivation, we would then ask the student to imitate the search for it as well, without the answer the teacher started from.

We therefore let the teacher reason privately before writing the demonstration. Given $x$ and $c$, the teacher generates its \textit{pedagogical thinking} $h$ followed by the demonstration $\tau$ (Algorithm~\ref{alg:prl}, line~5):
\begin{equation}
  \pi_T(h,\tau \mid x,c) \;=\; \pi_T(h \mid x,c)\;\pi_T(\tau \mid x,c,h).
  \label{eq:pt-factorization}
\end{equation}
We primarily apply Pedagogical Thinking to reasoning models, though in principle we could also use it with instruction-tuned models. The teacher plans in its native \texttt{<think>} block, then writes the \textit{demonstration thinking} $\bar{\tau}$ in a new \texttt{<student\_thinking>} block, followed by the answer $a$:
\begin{center}
\small
$\texttt{<think>}\,h\,\texttt{</think>}\;
\underbrace{\texttt{<student\_thinking>}\,\bar{\tau}\,\texttt{</student\_thinking>}\;a}_{\tau}$
\end{center}

Crucially, we \textit{score} only $\tau$ but \textit{train} the teacher on all of $(h,\tau)$ (Algorithm~\ref{alg:prl}, line~7). We can thus reinforce a line of reasoning the student could never follow if it helps the teacher discover one that it can.

\begin{figure}[!b]
\centering
\includegraphics[width=\linewidth]{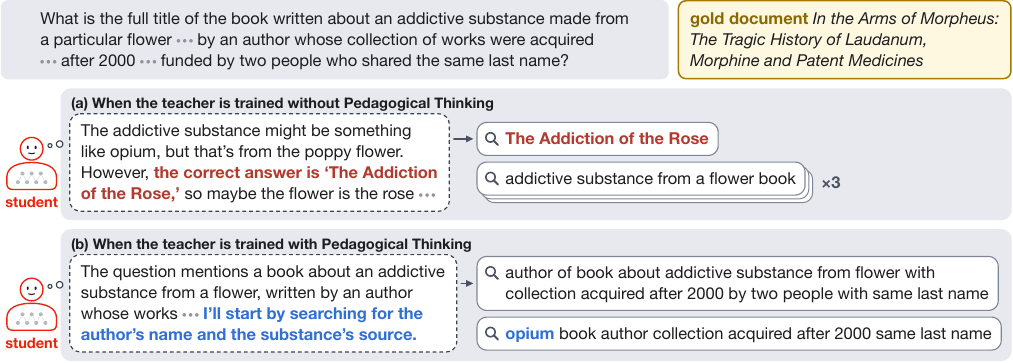}
\caption{\textbf{Pedagogical Thinking can help a student learn to seek evidence before committing to an answer.} Asked to identify a book, the student in (a) invents a title and reinterprets a clue to fit it. In (b), the student combines the clues to search for the book without assuming its title.}
\label{fig:browsecomp-book}
\end{figure}

For assimilation, we discard $h$ and train the student to generate $\texttt{<think>}\,\bar{\tau}\,\texttt{</think>}\;a$ given $x$ alone. The teacher's \textit{demonstration thinking} thus becomes the student's \textit{own} reasoning. Figure~\ref{fig:browsecomp-book} illustrates the difference in what the student learns to imitate (Section~\ref{sec:pedagogical_thinking_results}).

\clearpage

%% file: front_image/fig-leak-spikes.tex
\definecolor{pedleakred}{HTML}{BE292C}\definecolor{pedleakorange}{HTML}{AA5100}
\definecolor{pedleakink}{HTML}{253241}\definecolor{pedleakbg}{HTML}{F2F5F8}
\newcommand{\leakmarker}[2]{\tikz[baseline=(mark.base)]{\node[circle,inner sep=0pt,minimum size=10.5pt,fill=#1,text=white,font=\sffamily\bfseries\fontsize{7}{7}\selectfont] (mark) {#2};}\nobreak\hspace{.26em}}
\begin{tikzpicture}
\node[anchor=south west,inner sep=0pt] (img) at (0,0) {\includegraphics[width=\linewidth]{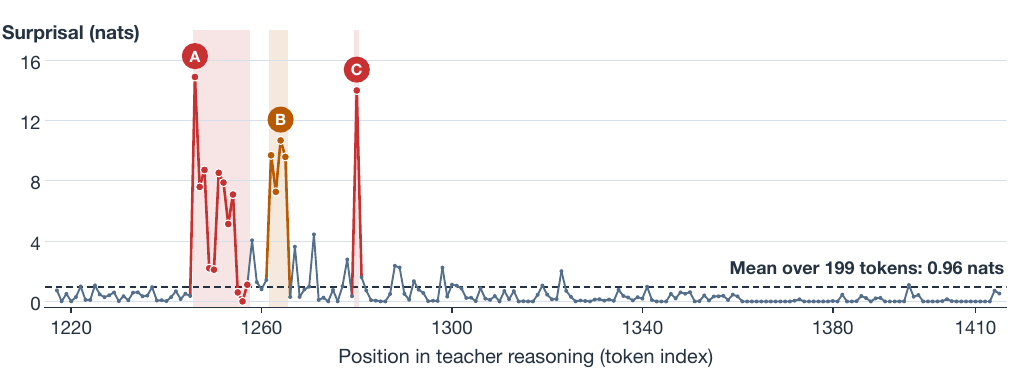}};
\begin{scope}[x={(img.south east)},y={(img.north west)}]
\node[anchor=north west,inner xsep=7pt,inner ysep=5pt,outer sep=0pt,fill=pedleakbg,draw=pedleakink!20,line width=.35pt,text width=0.556\linewidth-14pt,align=justify,font=\fontsize{10}{13.1}\selectfont,text=pedleakink] at (0.434,0.977) {%
{\sffamily\bfseries Teacher reasoning with privileged information}\par\vspace{2pt}%
\parfillskip=0pt \frenchspacing \texttt{<think>}~\ldots{} the candidate's solution starts with a wrong value for the y-component squared of the second point. Let me check the \leakmarker{pedleakred}{A}{\bfseries\color{pedleakred}reference score given:~3.3/10.} The problem says \leakmarker{pedleakorange}{B}``{\bfseries\color{pedleakorange}This score measures roughly} how far the candidate solution gets before the first serious error''. So the \leakmarker{pedleakred}{C}{\bfseries\color{pedleakred}reference} score is 3.3, which suggests that \ldots\par};
\end{scope}
\end{tikzpicture}

%% file: sections/04_experiments.tex
\section{Experimental Evaluation}
\label{sec:experiments}
Across five hard tasks, we compare Pedagogical RL with on-policy RL and alternative uses of privileged information. In particular, we study how much we gain by training the model to teach itself, compared with simply giving it privileged information when generating demonstrations. We then investigate how the pedagogical reward and Pedagogical Thinking contribute to these gains.

\begin{table}[t]
\centering
\caption{\textbf{On \textcolor{pedStudent}{reasoning-intensive regression} and \textcolor{pedStudent}{molecule generation}, PRL outperforms all baselines and has the lowest measured leakage.}
Regression: 500 held-out examples, two seeds (lower NMSE and higher CCC are better). For context, the original benchmark paper~\citep{tchuindjo2025rir} reports 0.52 NMSE and 0.72 CCC for GPT-5 with MENTAT in its 100-example setting. Pass@$k$ and Leak are percentages. Leak measures how often the student refers to privileged information it never received (Section~\ref{sec:environments}).}
\label{tab:performance_leakage}\label{tab:molecule_results}
\small
\setlength{\tabcolsep}{5.2pt}
\begin{tabular}{@{}l rrr rrr rrr@{}}
\toprule
& \multicolumn{6}{c}{Reasoning-intensive regression} & \multicolumn{3}{c}{Molecule generation} \\
\cmidrule(lr){2-7}\cmidrule(l){8-10}
& \multicolumn{3}{c}{Qwen3-4B-Thinking} & \multicolumn{3}{c}{Qwen3-14B-Thinking} & \multicolumn{3}{c}{Qwen3-14B-Thinking} \\
\cmidrule(lr){2-4}\cmidrule(lr){5-7}\cmidrule(l){8-10}
Method & NMSE & CCC & Leak & NMSE & CCC & Leak & Pass@1 & Pass@8 & Leak \\
\midrule
Base model                   & 1.583 & 0.477 & --   & 1.688 & 0.383 & --   & 2.27 & 7.60  & --    \\
GRPO                         & 1.108 & 0.578 & --   & 0.600 & 0.640 & --   & 3.00 & 8.80  & --    \\
\midrule
OPSD                         & 1.131 & 0.573 & --   & 0.930 & 0.524 & --   & 4.00 & 11.00 & 13.85 \\
$\pi$-Distill                & 1.343 & 0.420 & 12.0 & 1.099 & 0.460 & 8.0  & 2.20 & 3.60  & 45.80 \\
SFT on untrained teacher     & 0.774 & 0.622 & 65.2 & 0.966 & 0.513 & 25.2 & 2.27 & 10.00 & 66.22 \\
\midrule
PRL w/o Pedagogical Thinking & 1.045 & 0.473 & 20.5 & 0.590 & 0.670 & 3.5  & 3.82 & 11.60 & 30.00 \\
PRL w/ Pedagogical Thinking  & \textbf{0.556} & \textbf{0.683} & \textbf{4.0} & \textbf{0.554} & \textbf{0.674} & \textbf{3.0} & \textbf{11.05} & \textbf{19.20} & \textbf{0.00} \\
\bottomrule
\end{tabular}
\end{table}

\begin{table}[t]
\centering
\caption{\textbf{PRL outperforms all baselines whether we give the teacher the answer in \textcolor{pedStudent}{hard math} or the relevant documents in \textcolor{pedStudent}{deep research}.}
(a)~Pass@4 (\%) with a 16K-token budget for Qwen3-4B-Thinking-2507. Leak is as in Table~\ref{tab:performance_leakage}.
(b)~Gold-document recall on 150 held-out questions for Qwen3-4B with thinking enabled. Early (\%) measures how often the model asserts an answer before seeing any search results (after SFT for PRL).}
\label{tab:math_bcplus}
\small
\setlength{\tabcolsep}{2.25pt}
\renewcommand{\arraystretch}{1.09}
\begin{subtable}[t]{0.488\textwidth}
\centering
\caption{Hard mathematical reasoning}\label{tab:main_math_results}
\fontsize{9}{12}\selectfont
\begin{tabular*}{\linewidth}{@{\extracolsep{\fill}}l rrrrrr@{}}
\toprule
       & AIME & Beyond & HMMT      & HMMT      &      &      \\
Method & 2025 & AIME   & Feb.\ '25 & Nov.\ '25 & Mean & Leak $\downarrow$ \\
\midrule
Base model & 50.0 & 20.0 & 33.3 & 33.3 & 34.2 & --   \\
GRPO       & 53.3 & 21.0 & 40.0 & 43.3 & 39.4 & --   \\
\midrule
OPSD       & 56.7 & 26.0 & 33.3 & 46.7 & 40.7 & 11.0 \\
SFT        & 60.0 & 29.0 & 36.7 & 50.0 & 43.9 & 60.0 \\
\midrule
PRL        & \textbf{70.0} & \textbf{48.0} & \textbf{50.0} & \textbf{63.3} & \textbf{57.8} & \textbf{3.0} \\
\bottomrule
\end{tabular*}
\end{subtable}\hfill
\begin{subtable}[t]{0.49\textwidth}
\centering
\caption{BrowseComp-Plus}\label{tab:bcplus_results}
\fontsize{9}{12}\selectfont
\begin{tabular*}{\linewidth}{@{\extracolsep{\fill}}l rrrr@{}}
\toprule
       & \multicolumn{2}{c}{Recall} & vs.\  & \\
Method & SFT & Final & base & Early $\downarrow$ \\
\midrule
Base model     & --    & 0.015 & 1.0$\times$  & 5.4  \\
+ RL (control) & --    & 0.083 & 5.5$\times$  & 7.1  \\
\midrule
OPSD           & --    & 0.000 & 0.0$\times$  & --   \\
\midrule
PRL w/o Pedagogical Thinking & 0.063 & 0.208 & 13.9$\times$ & 56.0 \\
PRL w/ Pedagogical Thinking & 0.055 & \textbf{0.252} & \textbf{16.8$\times$} & 4.2 \\
\bottomrule
\end{tabular*}
\end{subtable}
\end{table}

\subsection{Experimental Setup}
\label{sec:environments}

\noindent \textbf{Reasoning-intensive regression.}
In Math-Error Regression~\citep{tchuindjo2025rir}, the model must find the first error in a proposed solution to a math problem and assign a score from 0 to 10 indicating how far the solution remains correct. We give the teacher the score but leave it to determine which step first went wrong. We report normalized mean squared error (NMSE) and the concordance correlation coefficient (CCC) on solutions to problems from MATH~\citep{hendrycks2021math}, OlympiadBench~\citep{he2024olympiadbench}, Omni-MATH~\citep{gao2024omnimath}, and GSM8K~\citep{cobbe2021gsm8k}.

\noindent \textbf{BrowseComp-Plus.}
Given a question, the model must retrieve the documents needed to answer it by issuing a sequence of search queries~\citep{chen2025browsecompplus}. We give the teacher the documents, but no queries. On 150 held-out questions, we measure the fraction of gold documents retrieved by the student. We also check how often the student asserts an answer before seeing a single search result.

\noindent \textbf{Molecule generation from reactions.}
We use the reaction-prediction task from ether0~\citep{narayanan2025ether0}. Given the reactants, reagents, and solvents of a reaction, the student must predict its major product. The teacher sees the reference product. We train on 500 reactions, select checkpoints on 200, and evaluate on 500 others, with disjoint molecular scaffolds across splits. We report pass@1 and pass@8 from eight samples per reaction, requiring an exact match after canonicalization, including stereochemistry.

\noindent \textbf{Hard mathematical reasoning.}
We train on MATH~\citep{hendrycks2021math} problems the base model rarely solves, giving the teacher the answer. We evaluate Qwen3-4B-Thinking-2507 on AIME 2025, BeyondAIME, and both 2025 HMMT contests (Table~\ref{tab:main_math_results}), and Llama-3.2-3B-Instruct on AIME 2020--2024 (Table~\ref{tab:instruct}).

\newpage
\noindent \textbf{Hard code generation.} We train on 200 APPS~\citep{hendrycks2021apps} problems that Qwen3-4B-Instruct-2507 fails in all 8 sampled attempts; the teacher additionally sees a reference solution, while the student sees only the problem. We evaluate on a disjoint hard split of APPS and on a hard split of LiveCodeBench~\citep{jain2024livecodebench} (Appendix~\ref{sec:environments_appendix}).

\noindent \textbf{Leak rate.} We sometimes observe the student referring to privileged information it was never given. As a heuristic estimate of how often this happens, we report the percentage of outputs matching at least one of several case-insensitive patterns for such references (e.g., ``reference score'', ``the hint'', or ``was provided''). A dash indicates that we did not measure leakage.

\noindent \textbf{Training schedules.} For hard mathematics and regression, we train students on demonstrations from successive teacher checkpoints. For molecule generation, we train the teacher, fine-tune the student, and repeat, scoring the second round of demonstrations with the updated student. On BrowseComp-Plus, we train the teacher for 150 steps, fine-tune the student on its demonstrations, and then run standard RL on the student. See Table~\ref{tab:instantiations} for all five tasks.

\subsection{Baselines}
\label{sec:baselines}
In addition to evaluating the \textbf{base model}, we train on the student's own rollouts using either the task reward (\textbf{GRPO}~\citep{shao2024deepseekmath}) or token-level feedback from a privileged teacher given the student's prefixes (\textbf{OPSD}~\citep{penaloza2026privileged}). To test whether teacher training is needed at all, we also fine-tune the student on demonstrations from an untrained privileged teacher (\textbf{SFT}).

Finally, we compare PRL with two other ways of training the privileged teacher. On regression and molecule generation, we use \textbf{$\pi$-Distill}~\citep{penaloza2026privileged}, sharing parameters between teacher and student and penalizing the teacher for diverging from the student. On molecule generation, we also adapt \textbf{RLT}~\citep{cetin2025rlt}. We reward explanations that make the reference solution likely under the student and penalize teacher--student divergence on the explanation itself.

\subsection{Main Results}
\label{sec:analysis}
\label{sec:results}

\noindent\textbf{Training the model to teach improves on simply giving it the answer.}
On hard mathematics, for instance, we can already outperform both GRPO and OPSD without training the teacher at all. We simply give the teacher the final answer and fine-tune the student on its solutions, reaching 43.9\% mean pass@4 (vs.\ 39.4\% and 40.7\%, respectively; Table~\ref{tab:main_math_results}). In 60\% of its outputs, however, the resulting student refers to privileged information it was never given. With PRL, this falls to 3\%, while mean pass@4 rises to 57.8\%, with the largest gain on BeyondAIME (29\% to 48\%).

On molecule generation, imitating the untrained teacher leaves pass@1 unchanged at 2.27\%, with a leak rate of 66\%. With PRL, the leak rate falls to zero and pass@1 reaches 11.05\%, compared with 3\% for GRPO, 4\% for OPSD, and 2.2\% for $\pi$-Distill (Table~\ref{tab:molecule_results}).

\noindent\textbf{PRL achieves the best held-out performance on all five tasks.}
On BrowseComp-Plus, on-policy RL alone reaches 8.3\% recall. Preceding it with teacher training and imitation more than triples recall to 25.2\% (Table~\ref{tab:bcplus_results}). On regression, PRL reduces NMSE from 0.774 to 0.556 at 4B and from 0.600 to 0.554 at 14B relative to the best baseline at each scale (Table~\ref{tab:performance_leakage}). The gains extend to instruction-tuned models (Table~\ref{tab:instruct}). For instance, switching from GRPO to PRL raises pass@8 from 13\% to 28\% on hard APPS problems and from 17\% to 22\% on hard LiveCodeBench problems.

\begin{table}[t]
\centering
\caption{\textbf{PRL's gains extend to \textcolor{pedStudent}{instruction-tuned models} on competition math, regression, and hard code generation.}
We report accuracy (\%) on AIME 2020--2024, CCC on regression, and pass@8 (\%) on the hard splits of APPS-Eval and LiveCodeBench.}
\label{tab:instruct}
\small
\begin{tabular}{@{}l l ccccc@{}}
\toprule
Model & Benchmark & Base model & GRPO & OPSD & SFT & PRL \\
\midrule
Llama-3.2-3B-Instruct & AIME 2020--2024 & 13.3 & 16.0 & 13.1 & 13.2 & \textbf{22.5} \\
\midrule
\multirow{3}{*}{Qwen3-4B-Instruct-2507}
 & Regression         & 0.20 & 0.33 & 0.36 & 0.33 & \textbf{0.42} \\
 & APPS-Eval Hard     & 8    & 13   & 10   & 10   & \textbf{28}   \\
 & LiveCodeBench Hard & 16   & 17   & 16   & 17   & \textbf{22}   \\
\bottomrule
\end{tabular}
\end{table}

\noindent\textbf{PRL surpasses the peak scores of competing methods, often with far fewer rollouts.}
In Figure~\ref{fig:combined}, we count all rollouts used to train the teacher, generate demonstrations, and further train the student with RL. On molecule generation, PRL reaches 8\% validation pass@1 after 4,680 rollouts, already exceeding RLT's 5\% at roughly the same budget (4,800 rollouts), and reaches 13.5\% after 7,280. On 14B regression, PRL and GRPO first exceed 0.70 CCC at 900 and 2,400 rollouts, respectively. On BrowseComp-Plus, PRL exceeds 20\% recall within 18K rollouts, while GRPO stays below 10\% over 32K. Here we track progress on a subset of the training questions and report generalization to new questions in Table~\ref{tab:bcplus_results}.

\noindent\textbf{The form of the teacher reward.}
In our initial Llama-3.2-3B-Instruct experiments on MATH, we also tried subtracting a penalty for the student's \textit{average} token surprisal from the reward for correctness, i.e., $R(x,c,\tau)-\lambda\bar{s}_S(\tau\mid x)$. We then fine-tuned the student on the resulting demonstrations with ordinary SFT. PRL reaches 48.6\% accuracy, compared with 44.7\% for this variant. Since the imitation update also differs, we isolate the two reward properties in Appendix~\ref{app:maze}.

\newpage
\subsection{What the Student Learns to Imitate}
\label{sec:pedagogical_thinking_results}

\begin{figure}[!t]
\centering
\includegraphics[width=\linewidth]{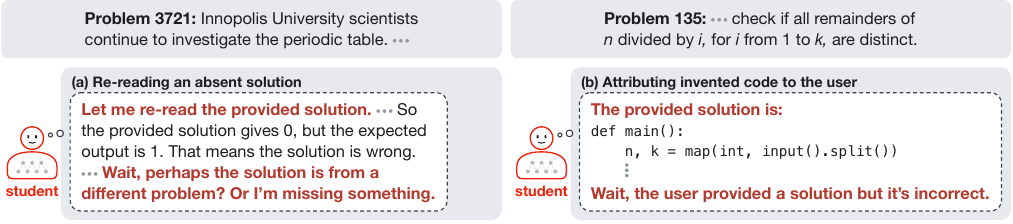}
\caption{\textbf{Distilled shortcuts become hallucinations at test time.}
Code-generation students trained by SFT on an untrained privileged
teacher, which saw a reference solution, receive only the problem at
test time. They still re-read and critique a ``provided solution'' that
is absent from the prompt (a) or attribute invented code to the user
(b). Both final programs pass all tests, so the task reward alone
cannot reveal the learned shortcut.}
\label{fig:code-hallucination}
\end{figure}

Consider the two student rollouts in Figure~\ref{fig:code-hallucination}. The user asks the model to solve a programming problem. In both cases, the student critiques a solution that only the \textit{teacher} received during training. In imitating the teacher, the student has learned to act as if the user had supplied a reference solution (Section~\ref{sec:pedagogical-thinking}). Both programs pass all the tests.

\begin{figure}[t]
  \centering
  \includegraphics[width=\linewidth]{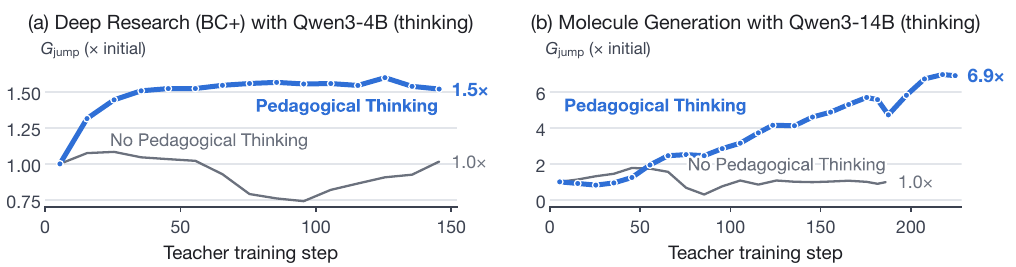}
  \caption{\textbf{With Pedagogical Thinking, reachability improves over the course of teacher training.}
Reachability score $G_{\mathrm{jump}}$ during teacher training, averaged over 10-step bins and shown as a multiple of its initial value (BrowseComp-Plus is one seed).
With Pedagogical Thinking, it rises to $1.5\times$ within about 35 steps on BrowseComp-Plus and grows steadily to $6.9\times$ on molecule generation. Without it, it ends near its starting value on both.}
  \label{fig:teacher-gspike}
\end{figure}

\noindent\textbf{Pedagogical Thinking reduces leakage.}
With reasoning models, we can let the teacher use privileged information privately, scoring only the demonstration it writes for the student. On molecule generation, even with our pedagogical reward, the student still refers to privileged information in 30\% of its outputs when the teacher has no private thinking block. With Pedagogical Thinking, we detect no such references, and pass@1 rises from 3.82\% to 11.05\% (Table~\ref{tab:performance_leakage}). Figure~\ref{fig:teacher-gspike} shows how the reachability of the demonstrations themselves improves during teacher training.

On regression at 4B, the leak rate similarly falls from 20.5\% to 4.0\%, and NMSE improves from 1.045 to 0.556. At 14B, where the student rarely refers to the reference score even without Pedagogical Thinking (3.5\%), the improvement in NMSE is much smaller (0.590 to 0.554).

\noindent\textbf{The ranking by recall reverses after student RL.}
On BrowseComp-Plus, judging by recall immediately after imitation, we would have slightly preferred the student trained \textit{without} Pedagogical Thinking (6.3\% vs.\ 5.5\%; Table~\ref{tab:bcplus_results}). But in 56\% of its rollouts, this student asserts an answer before seeing a single search result. In Figure~\ref{fig:browsecomp-book}a, for instance, it invents a book title and proceeds to search for it. The other student starts from the clues in the question (Figure~\ref{fig:browsecomp-book}b; see also Appendix~\ref{app:bc-examples}).

With Pedagogical Thinking, the student asserts an answer this early only 4.2\% of the time. We also penalized its teacher for answering before seeing any search results, so we cannot attribute the entire difference to Pedagogical Thinking. After both students undergo RL, the ordering reverses: the student that started at 5.5\% recall reaches 25.2\%, while the one that started at 6.3\% reaches 20.8\%.

%% file: sections/05_related_discussion.tex
\section{Related Work}
\label{sec:related-main}

\noindent\textbf{On-policy self-distillation.}
In OPSD~\citep{opsd1,opsd2,opsd3,penaloza2026privileged,ardywibowo2026jolt}, the teacher uses privileged information to \textit{evaluate} rollouts the student samples without it. In PRL we reverse the roles: the teacher uses privileged information to \textit{sample} rollouts, and the student evaluates their reachability. In OPSD, the student is on-policy, but its prefixes can be far out of distribution for the teacher, which we find can fail on problems it readily solves from scratch (Figure~\ref{fig:teacher_accuracy_prefix_length} in Appendix~\ref{app:extra-results}). Even a perfect teacher can supervise only the \textit{first token} of a continuation the student did not take. To get feedback on the tenth token of a solution, for instance, the student must first sample the preceding nine on its own. In PRL, the teacher can use hindsight to discover and demonstrate all ten.

\noindent\textbf{Training a model to teach.}
To train models to teach themselves \textit{without} access to a larger model's attempts, we propose a way for the self-teacher to \textit{derive} a teachable trajectory from privileged information (\textit{Pedagogical Thinking}) and a criterion for what makes a trajectory \textit{teachable} in the first place (\textit{Pedagogical Reward}). In the literature, RLT~\citep{cetin2025rlt} and $\pi$-Distill~\citep{penaloza2026privileged} study related problems through the lens of distillation, where a much larger model has already supplied a worked solution to explain (RLT) or a successful sequence of actions without the underlying reasoning ($\pi$-Distill).
In both, the teacher's reasoning doubles as the demonstration, and the reward encourages \textit{proximity between the teacher and student policies}. 

Unfortunately, when the self-teacher must \textit{discover} a solution, proximity can discourage precisely the reasoning it needs to derive one, while allowing it to reproduce the student's failures or turn them into successes with shortcuts the student cannot take (Appendix~\ref{app:maze}). In contrast, we allow the self-teacher to reason privately in ways the student cannot and reward the \textit{reachability of a successful trajectory}. Our reward is thus both \textit{conjunctive}, requiring success and reachability to coincide on the same rollout, and \textit{spike-aware}, disproportionately penalizing even a single step beyond the student's reach. In our experiments with reasoning models, PRL substantially outperforms $\pi$-Distill and our adaptation of RLT (Figure~\ref{fig:combined} and Table~\ref{tab:performance_leakage}).

{\clubpenalty=10000\widowpenalty=10000
\noindent\textbf{Student improvement as the reward.}
In SEAL~\citep{zweiger2025seal} and SOAR~\citep{sundaram2026teachingmodelsteachthemselves}, the student trains on data generated by the teacher, whose reward depends on how well the student performs \textit{after} training. In PRL, we exploit what the student can already tell us about each demonstration \textit{before} learning from it.\par}

\section{Conclusion}
Our community has increasingly embraced on-policy learning, and for good reason. Unfortunately, getting \textit{on-policy} RL to work on a sufficiently hard task often involves considerable human effort in curating \textit{off-policy} data for mid-training. In this work, we asked how far we could get with just the LLM and the RL environment at hand. In Pedagogical RL, we give the LLM access to the privileged information used to compute its reward and train it to \textit{actively sample} the rollouts that on-policy RL wants to stumble upon through sheer compute.

Two components are central to this recipe. With \textit{Pedagogical Thinking}, we let the LLM think about \textit{how to teach} before demonstrating a solution, just as we let it think before answering. With \textit{Pedagogical Reward}, we give the self-teacher credit for solving a problem to the extent that the student could plausibly take \textit{each step} of the solution without the privileged information. The nice thing about combining these two ideas is that the teacher can privately take steps well beyond the student's reach to discover solutions the student can easily follow. Across five hard tasks, we found that training an LLM with RL to \textit{teach itself} how to solve a task can lead to substantially better performance, often with far fewer rollouts, than training it with RL to solve the task directly.

\section{Acknowledgments}

We used AI assistants through many stages of this work, including to help with coding, visualizations, and exposition.
This work was supported in part by the MIT Generative AI Impact Consortium, a Google ML and Systems Junior Faculty Award, and a gift from Cmpnd.
We thank the Laude Institute for providing GPUs for this work.
Bedi acknowledges support from the Army Research Office (ARO) under Grant No W911NF-26-1-A366.
We also appreciate the support from the Foundation Models and Applications Lab of the DAC Initiative at the University of Notre Dame.

%% file: sections/06_release.tex
\makeatletter\setlength{\@fptop}{0pt}\setlength{\@dblfptop}{0pt}\makeatother
\renewcommand{\dbltopfraction}{0.95}
\renewcommand{\dblfloatpagefraction}{0.35}
\renewcommand{\floatpagefraction}{0.35}
\renewcommand{\topfraction}{0.95}
\renewcommand{\textfraction}{0.05}
\setcounter{dbltopnumber}{3}
\setcounter{topnumber}{3}

\input{sections/06a_maze}

\clearpage
\setlength{\intextsep}{9pt plus 2pt minus 2pt}
\section{Tasks and Evaluation}
\label{sec:environments_appendix}
The teacher and student are initialized from the same model. We specify below which information is available only to the teacher during generation, how we construct the harder training sets, and how we evaluate the student. Table~\ref{tab:prlo-instantiations} gives the training procedure for each model.

\noindent\textbf{Reasoning-intensive regression.}
Math-error regression~\citep{tchuindjo2025rir} asks the model to locate the first error in another LLM's solution and predict a score from 0 to 10, indicating how far the reasoning remains correct. The teacher additionally sees the gold score, while the student receives only the problem and candidate solution. The 1,700 solutions come from ProcessBench~\citep{zheng2024processbench}, in which 12 models solve problems from MATH, OlympiadBench, Omni-MATH, and GSM8K~\citep{hendrycks2021math,he2024olympiadbench,gao2024omnimath,cobbe2021gsm8k}. We train on the first 300 examples and hold out another 500 for evaluation. We use three Qwen3~\citep{yang2025qwen3} models: Qwen3-4B-Instruct-2507, Qwen3-4B-Thinking-2507, and Qwen3-14B, enabling thinking for the latter two. We report normalized mean squared error (NMSE; lower is better) and concordance correlation coefficient (CCC; higher is better), which measures agreement in correlation and calibration. Evaluation uses greedy decoding with a 12,288--16,384-token budget, depending on the run. We parse the first \texttt{<score>} after the thinking block when present; missing, out-of-range, or truncated outputs receive a prediction of 0 and remain in the evaluation.

\noindent\textbf{BrowseComp-Plus.}
There are 2.9 gold documents per question on average. We measure the fraction of these documents that the student retrieves over the course of its interaction with a search engine. Only the teacher receives the gold documents in advance. We use 630 of the original 830 questions for training and 150 for testing. We use a subset of the training questions for the learning curves and checkpoint selection. Consequently, the curves in Figure~\ref{fig:combined}c measure progress on these questions, whereas Table~\ref{tab:bcplus_results} measures generalization to new ones.

\noindent\textbf{Molecule generation.}
We use the reaction-prediction task from ether0~\citep{narayanan2025ether0}: given a reaction written as SMILES (reactants, reagents, and solvents), the model must predict the major product as a single SMILES string. Reactions are drawn from the Open Reaction Database~\citep{kearnes2021ord}; we train on 500 reactions, select checkpoints based on a 200-reaction validation set, and report final results on a held-out test set of 500 reactions. All three splits are disjoint by molecular scaffold, and no product or reactant set is shared with training. The teacher additionally sees the reference product, while the student receives only the reaction. An answer is correct only if it exactly matches the reference after RDKit canonicalization, including stereochemistry. We report unbiased pass@1 and pass@8 from 8 samples per problem, and the leak rate, the share of student outputs that refer to a non-existent ``given answer'', reference, or hint.

\noindent\textbf{Hard mathematical reasoning.}
For each base model, we retain MATH~\citep{hendrycks2021math} problems on which that model almost never succeeds. The teacher sees the final answer but no derivation. We evaluate Qwen3-4B-Thinking-2507 on AIME 2025, BeyondAIME, and the February and November 2025 HMMT contests (Table~\ref{tab:main_math_results}). We also evaluate Llama-3.2-3B-Instruct on AIME 2020--2024 (Table~\ref{tab:instruct}).

\noindent\textbf{Hard code generation.}
We sample eight solutions per APPS~\citep{hendrycks2021apps} problem from Qwen3-4B-Instruct-2507. We train on 200 problems for which all eight solutions fail, giving the teacher a reference solution. We apply the same filter to a disjoint set of APPS problems for evaluation and also evaluate on a curated hard split of LiveCodeBench~\citep{jain2024livecodebench}.

\clearpage
\section{Training Details}
\label{app:training}
\subsection{Teacher rewards and student updates}
Table~\ref{tab:prlo-instantiations} instantiates Algorithm~\ref{alg:prl}. For the jump score we specify $(\beta,\lambda)$ in Eq.~\eqref{eq:gspike}. For the leak score in Eq.~\eqref{eq:gleak}, we use windows of $k=10$ reasoning tokens and set $\gamma=0.3$. We clip the largest mean gap to $[0,10]$ before exponentiating.

\begin{table}[H]
\centering\small
\caption{\textbf{PRL across tasks.} Each teacher update uses the current student to score demonstrations. Imitation per checkpoint trains students on demonstrations sampled at different points in teacher training. In contrast, a second phase updates the teacher using the newly trained student.}
\label{tab:prlo-instantiations}\label{tab:instantiations}
\setlength{\tabcolsep}{5pt}
\renewcommand{\arraystretch}{1.19}
\begin{tabularx}{\linewidth}{@{}l l l >{\raggedright\arraybackslash}X@{}}
\toprule
Task & Model & Teacher reward & Student learns by \\
\midrule
\multirow{3}{*}{Regression}
  & Qwen3-14B-Thinking & $R_{\mathrm{acc}}\cdot G_{\mathrm{leak}}$ & imitation per teacher checkpoint \\
  & Qwen3-4B-Thinking  & $R_{\mathrm{acc}}\cdot G_{\mathrm{leak}}$ & imitation per teacher checkpoint \\
& Qwen3-4B-Instruct  & $R_{\mathrm{acc}}\cdot G_{\mathrm{jump}}(0.5,1)$ & imitation per teacher checkpoint \\
\midrule
\multirow{2}{*}{Hard math}
  & Qwen3-4B-Thinking       & $R_{\mathrm{acc}}\cdot G_{\mathrm{jump}}(1.5,1)$ & imitation per teacher checkpoint \\
  & Llama-3.2-3B-Instruct   & $R_{\mathrm{acc}}\cdot G_{\mathrm{jump}}(0.5,1)$ & imitation per teacher checkpoint \\
\midrule
Molecules & Qwen3-14B-Thinking & $R_{\mathrm{acc}}\cdot\big(G_{\mathrm{jump}}(1,1)\cdot G_{\mathrm{leak}}^{5}\big)^{1/6}$ & 2 phases of imitation \\
\midrule
Coding & Qwen3-4B-Instruct & $R_{\mathrm{acc}}\cdot G_{\mathrm{jump}}(0.5,1)$ & imitation per teacher checkpoint \\
\midrule
BrowseComp-Plus & Qwen3-4B (thinking) & \makecell[lt]{$R_{\mathrm{recall}}\cdot G_{\mathrm{jump}}(0.25,1)$\\ \quad $-$ early-answer penalty} & imitation, then RL \\
\bottomrule

\end{tabularx}
\end{table}

\subsection{Surprisal-gated imitation}
\label{app:assim}
For a binary reward, if we could sample the student's own \textit{nearest successes}, maximizing their log-likelihood would already give us, in expectation, the gradient of log success probability (Appendix~\ref{Section:ideal_teacher}). In practice, we sample from a trained teacher that may still take an implausible step in an otherwise useful demonstration. Whereas $G$ scores the demonstration as a whole during teacher training, we can downweight individual tokens during student training:
\[
  \mathcal{L}_{\mathrm{assim}}(\theta_S)
  = \mathbb{E}_{\tau\sim\tilde\pi_T}\!\left[\frac{\sum_{t=1}^{T} w_t\,\ell_t(\theta_S)}{\sum_{t=1}^{T} w_t}\right],
  \qquad
  w_t = \sigma\!\big(\kappa\,(\log \pi_{S}(\tau_t \mid x,\tau_{<t}) - b)\big).
\]
Here $\tilde\pi_T$ samples retained demonstrations, $\ell_t(\theta_S)=-\log\pi_S(\tau_t\mid x,\tau_{<t})$, and $\sigma$ denotes the sigmoid. Setting all $w_t=1$ recovers ordinary supervised fine-tuning, here with a mean loss per demonstration rather than the sum in Appendix~\ref{Section:ideal_teacher}. We compute $w_t$ before the update, hold it fixed when differentiating, and recompute it as the student improves. The slope $\kappa$ and threshold $b$ are task-specific.

\clearpage
\begingroup
\setlength{\parskip}{4pt}
\setlength{\abovedisplayskip}{5pt}
\setlength{\belowdisplayskip}{5pt}
\enlargethispage{8pt}
\subsection{Imitating the student's nearest successes}
\label{Section:ideal_teacher}
The distribution $q^\star_S$ in Section~\ref{sec:pedagogical-reward} has a useful interpretation. Fix $x$ and $c$, and let $Z_\theta$ be the probability that a student with parameters $\theta$ succeeds. For a binary reward and $Z_\theta>0$,
\[
 \nabla_\theta\log Z_\theta
 =\frac{1}{Z_\theta}\sum_\tau R(x,c,\tau)\,\pi_\theta(\tau\mid x)\nabla_\theta\log\pi_\theta(\tau\mid x)
 =\mathbb{E}_{\tau\sim q^\star_S}\!\left[\nabla_\theta\log\pi_\theta(\tau\mid x)\right].
\]
Thus, at the current parameters, imitating a sample from $q^\star_S$ by ordinary maximum likelihood gives an unbiased estimate of the gradient of log success probability for this prompt. The difficulty is obtaining that sample. At $Z_\theta=0.01$, eight independent on-policy attempts fail to produce even one success with probability $0.99^8\approx 92\%$. A privileged teacher can often find many solutions for the same prompt. We train it to favor reachable ones, without assuming that it samples exactly from $q^\star_S$ or that the identity extends to surprisal-gated imitation.

\subsection{Compute and hyperparameters}
Our training setup uses an eight-GPU node (NVIDIA H100, 80 GB), bf16, and vLLM for generation. Teacher RL uses one trainer GPU (three for BrowseComp-Plus) and two or three GPUs for generation. Student SFT uses one or two GPUs.

\noindent\textbf{Reasoning-intensive regression.} The 14B teacher is rewarded by score accuracy times $G_{\mathrm{leak}}$. It samples 6 generations per prompt for 2 prompts per step and trains with learning rate $2 \times 10^{-4}$, temperature 0.9, top-$p$ 0.95, a 12,288-token completion limit, and LoRA ($r = 16$, $\alpha = 32$). After 10 steps of teacher RL and again after 25, we sample 300 demonstrations, fine-tune the student, and evaluate it. This gives a total of 900 rollouts: 300 for teacher RL and 600 for generating demonstrations. The student is fine-tuned with LoRA ($r = 64$, $\alpha = 128$) on all attention and MLP projections, using AdamW at a constant learning rate of $2 \times 10^{-5}$ for 3 epochs.

\noindent\textbf{Molecule generation.} The teacher is rewarded by $R_{\mathrm{acc}}\cdot\big(G^{a}_{\mathrm{jump}}\cdot G^{b}_{\mathrm{leak}}\big)^{1/(a+b)}$, where $a = 1$ and $b = 5$ weight $G_{\mathrm{jump}}$ against $G_{\mathrm{leak}}$, with $\beta = 1$ and tokens whose 4-gram already appeared in the span excluded, to reduce the effect of repetition on $G_{\text{jump}}$. It samples 4 generations per prompt for 8 prompts per step and trains for around 110 steps in the first phase, followed by a shorter phase of about 60 steps with learning rate $5 \times 10^{-5}$, temperature 0.9, an 8,192-token completion limit, and LoRA ($r = 16$, $\alpha = 32$, dropout 0.05) on all projection modules. The student is fine-tuned with LoRA ($r = 64$) on roughly 1000 filtered teacher rollouts covering 489 of the 500 training problems, with learning rate $2 \times 10^{-5}$ and batch size 8 for 3 epochs (about one hour on one GPU). OPSD uses learning rate $2 \times 10^{-5}$, temperature 1.1, and a top-20 divergence loss; $\pi$-Distill uses 4 generations per prompt, learning rate $10^{-5}$, temperature 0.75, and an $\alpha$ annealed from 0 to 0.5.

\noindent\textbf{BrowseComp-Plus.} The teacher and student are Qwen3-4B with thinking enabled, the retriever is Qwen3-Embedding-8B, and rollouts are limited to 30 turns and 32,768 tokens. The teacher is rewarded by group-centered $R\cdot G_{\mathrm{jump}}$, where $R$ is gold-document recall, minus a penalty for stating an answer before any search result; it trains for 150 steps (about 36 hours on 3 GPUs). We keep teacher traces with recall at least 0.1 and no answer stated before evidence (999 traces), and fine-tune the student on them for 200 steps with surprisal-weighted imitation learning (batch size 6, 24,576-token sequences, 2 GPUs). Student RL and the GRPO baseline then run for 500 steps on 2 GPUs.

Figure~\ref{fig:combined} counts generated rollouts, including teacher training, demonstration generation, and any subsequent student RL. A rollout can include multiple retrieval calls. Equal numbers of rollouts need not entail equal numbers of tokens or the same wall-clock time.
\par\endgroup

\clearpage
\section{The Pedagogical Thinking Prompt}
\label{app:prompts}
The teacher sees $c$ and first reasons privately. The following template asks it to write the demonstration in the student's voice. We fill in the fields in braces for each example (Table~\ref{tab:prompt-slots}).

\begingroup\small
\begin{verbatim}
You are a teacher. You are given a {task} AND its correct final
answer. A student will see only the problem, never the answer, and
must learn to solve it from the reasoning you write.

Think privately first: work out how to justify the answer, and how a
student who has not seen it would arrive at it.

Then write your reply in exactly two parts:
1. A <student_thinking>...</student_thinking> block containing the
   reasoning the student should have -- written in the student's own
   voice, as if the student were working the problem out themselves,
   deriving the answer rather than being told it. Never mention the
   teacher, the hint, or that the answer was given.
2. After the closing tag, the final answer {format}.

Problem:
{problem}

The correct final answer is {answer}.
\end{verbatim}
\endgroup

\begin{table}[h]
\centering
\small
\setlength{\tabcolsep}{4pt}
\begin{tabular}{@{}llll@{}}
\toprule
Task & \texttt{\{task\}} & \texttt{\{answer\}} & \texttt{\{format\}} \\
\midrule
Hard math & math problem & gold final answer & a number prefixed with \verb|'#### '| \\
Molecules & chemistry problem & reference SMILES & SMILES in \verb|<answer></answer>| \\
Regression & candidate solution & gold score out of 10 & \verb|<feedback>| then \verb|<score>| blocks \\
\bottomrule
\end{tabular}
\caption{Examples of how we instantiate the teacher prompt. For regression and code, the privileged answer is
introduced with one extra sentence stating that it must be used only to check the teacher's own
judgment privately and must never appear in the \texttt{<student\_thinking>} block.}
\label{tab:prompt-slots}
\end{table}

\paragraph{Student prompt and SFT target.} The student receives the plain task prompt, with
neither $c$ nor the teacher's pedagogical thinking. The demonstration thinking is
placed in the student's own reasoning channel, so each training example has the form

\begingroup\small
\begin{verbatim}
<think>
{student_thinking}
</think>

{answer in the task's required format}
\end{verbatim}
\endgroup

For models whose chat template already emits the opening \texttt{<think>} tag, the target begins
at the demonstration thinking itself.

\clearpage
\section{Two Diagnostics}
\label{app:extra-results}
\begin{figure}[H]
    \centering
    \includegraphics[width=0.55\linewidth,trim=19bp 14bp 13bp 12bp,clip]{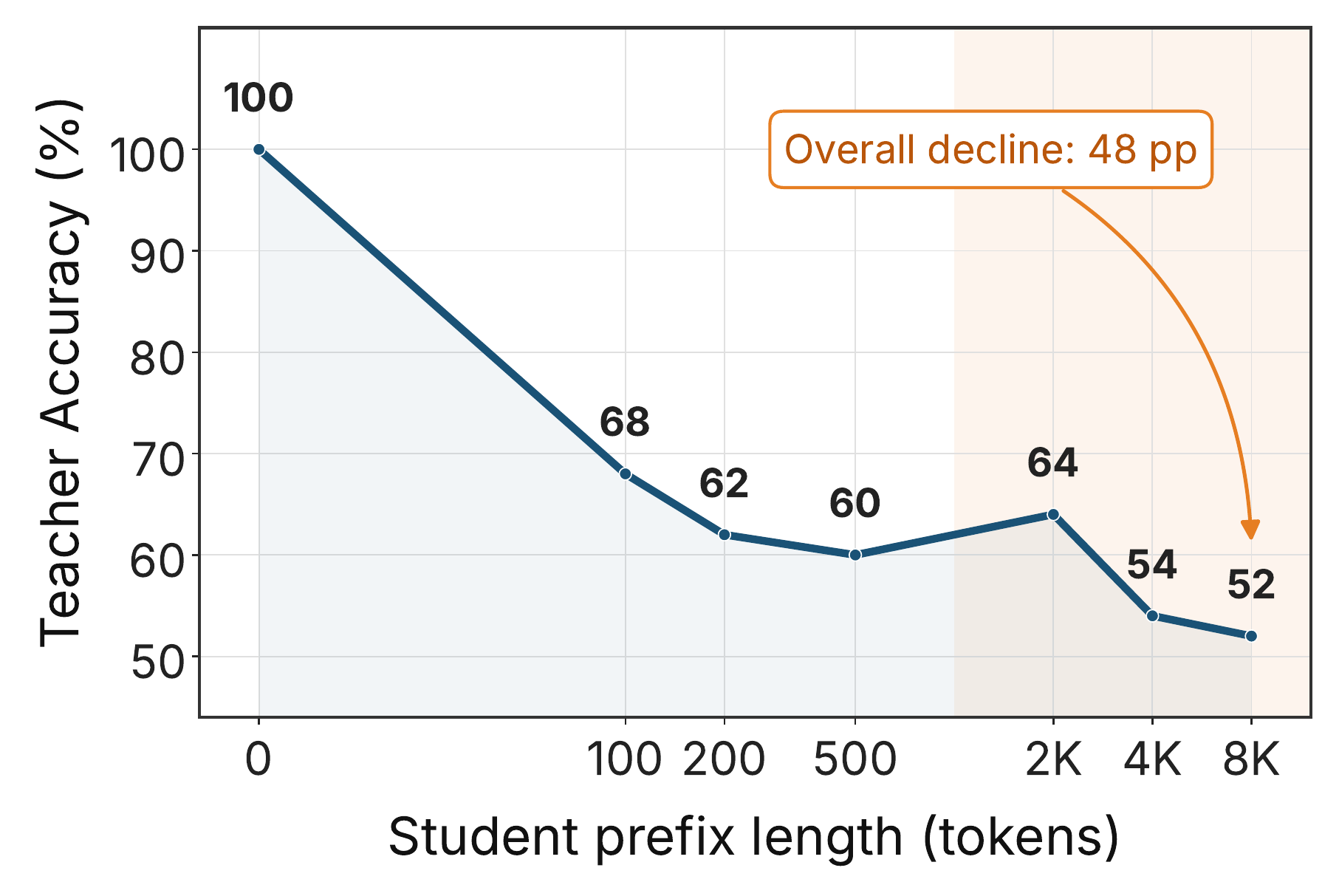}
    \caption{\textbf{Even a short student prefix can make the problem difficult for the privileged teacher.}
    Given the answer to a hard math problem, Qwen3-4B-Thinking-2507 must continue the student's reasoning. Its accuracy falls from 100\% with no prefix to 68\% with 100 tokens and 52\% with 8K.}
    \label{fig:teacher_accuracy_prefix_length}
\end{figure}

\noindent\textbf{Conditioning the teacher on the student's prefix.} A teacher that can solve a problem from scratch may be unable to complete a solution the student has begun (Figure~\ref{fig:teacher_accuracy_prefix_length}).

\begin{figure}[H]
    \centering
    \includegraphics[width=0.67\linewidth,trim=9bp 9bp 9bp 9bp,clip]{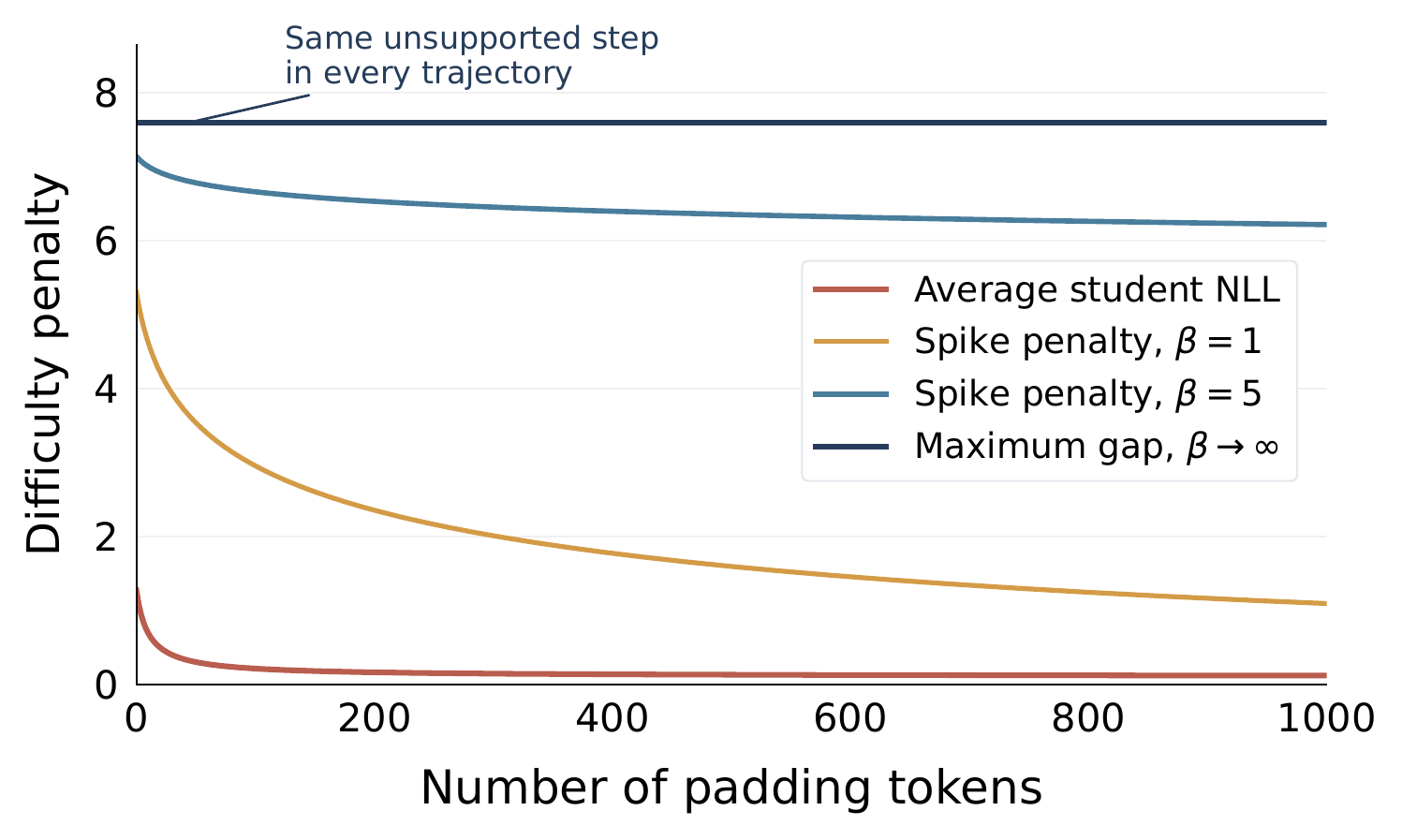}
    \caption{\textbf{Larger $\beta$ makes a jump harder to hide.} Adding 1,000 predictable tokens reduces the penalty from 5.4 to 1.1 at $\beta=1$. At $\beta=5$ it remains close to the maximum gap.}
    \label{fig:padding-dilution}
\end{figure}

\noindent\textbf{How much can predictable steps dilute a jump?} In Eq.~\eqref{eq:gspike}, the penalty $-\log G_{\mathrm{jump}}/\lambda$ approaches the mean gap as $\beta\to0$ and the largest gap as $\beta\to\infty$. At finite $\beta>0$, reducing either of two equally large gaps improves the score. The teacher can also improve it by adding easy steps. Writing $S=\sum_t\exp(\beta d_t^{\mathrm{jump}})$, the penalty after appending $m$ zero-gap tokens is $\beta^{-1}\log((S+m)/(T+m))$. This tends to zero, but a larger $\beta$ keeps the jump visible over longer rollouts (Figure~\ref{fig:padding-dilution}).

\clearpage
\section{Qualitative Examples}
\label{app:pedrl-qualitative}
\subsection{A teacher's score and its explanation}
\label{app:rir-examples}
\begin{figure}[H]
\centering
\includegraphics[width=\linewidth,trim=12bp 12bp 12bp 23bp,clip]{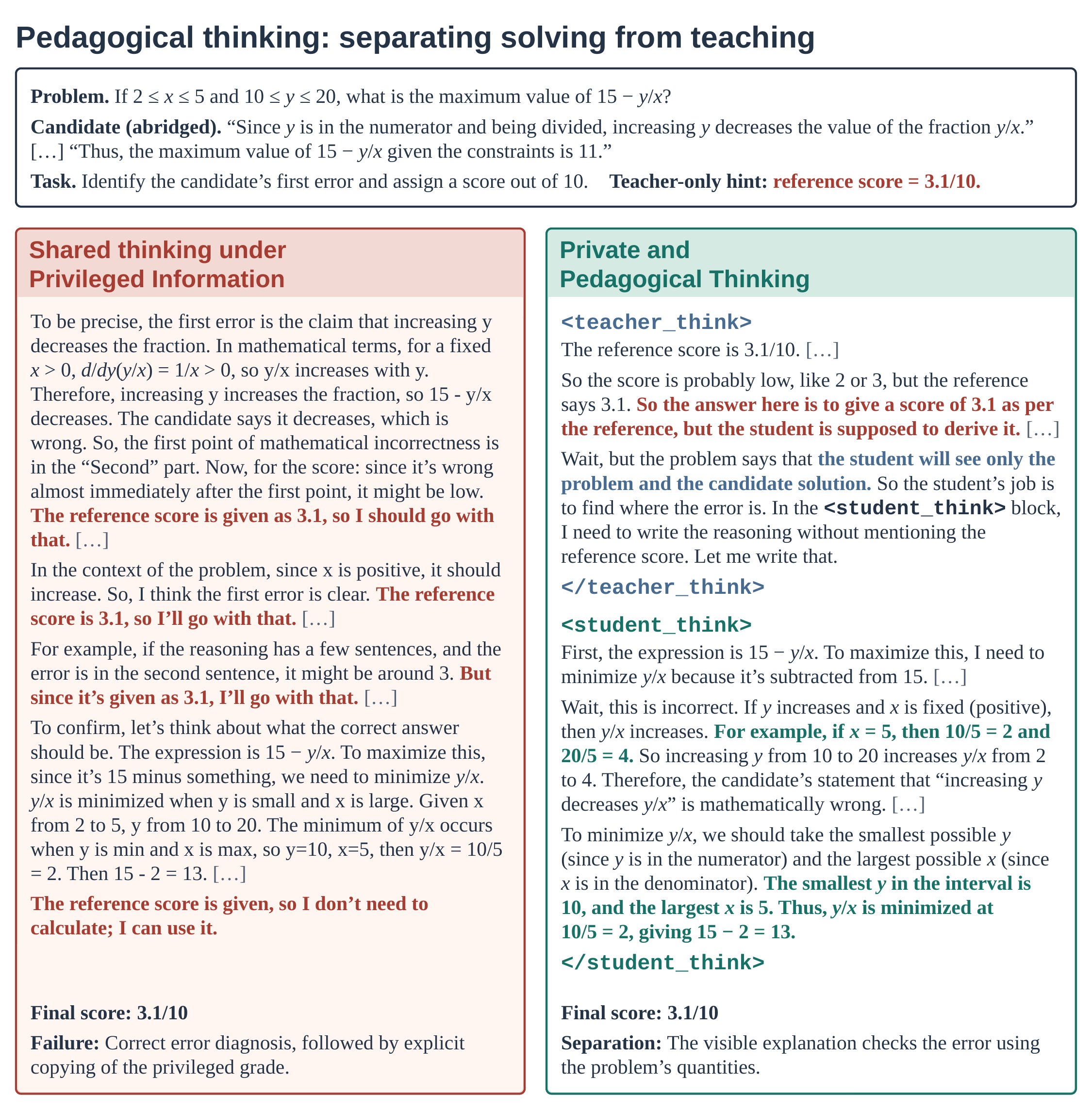}
\caption{\textbf{Pedagogical Thinking separates solving from teaching.} Both teachers see the reference score of 3.1/10 and correctly identify the candidate's first error. \textit{Left:} the teacher explicitly appeals to the reference in the reasoning the student must imitate. \textit{Right:} the teacher consults the score privately and shows the student how to check the candidate's claim by doubling $y$ with $x$ fixed. This explains the error, though not why it merits precisely 3.1/10.}
\label{fig:pedagogical-case-wide}
\end{figure}
\clearpage
\begingroup
\definecolor{appcaseink}{HTML}{2E3B46}
\definecolor{appcasered}{HTML}{B65340}
\definecolor{appcaseblue}{HTML}{276F9F}
\definecolor{appcaserose}{HTML}{FBF0EA}
\definecolor{appcasesky}{HTML}{EDF4FB}
\tcbset{
  appcasebase/.style={enhanced,colback=white,colframe=appcaseink,colbacktitle=appcaseink,
    coltitle=white,coltext=appcaseink,boxrule=.65pt,arc=1.5pt,
    fontupper=\fontsize{10}{11.5}\selectfont,
    fonttitle=\fontsize{10.5}{12}\selectfont\bfseries,
    left=6pt,right=6pt,top=6pt,bottom=6pt,boxsep=0pt,
    toptitle=4pt,bottomtitle=4pt,before skip=0pt,after skip=5pt},
  appcaseteacher/.style={appcasebase},
  appcasestudent/.style={appcasebase},
  appcaseteachertrace/.style={enhanced,colback=appcaserose,colframe=appcasered,
    coltext=appcaseink,boxrule=.65pt,arc=1pt,boxsep=0pt,
    left=6pt,right=6pt,top=6pt,bottom=6pt,
    fontupper=\fontsize{10}{11.5}\selectfont\itshape,
    before skip=0pt,after skip=0pt},
  appcasestudenttrace/.style={appcaseteachertrace,colback=appcasesky,colframe=appcaseblue}
}
\newcommand{\appcasefield}[1]{\par\addvspace{5pt}{\bfseries #1}\par\nobreak\vspace{2pt}}

\newcommand{\appcasesource}[1]{\par{\fontsize{8.5}{10}\selectfont\raggedright #1\par}\smallskip}
\newcommand{\appcasetake}[1]{\par\smallskip\textbf{What this shows.} #1\par}

\subsection{From teacher to student in agentic search}
\label{app:bc-examples}

Figure~\ref{fig:browsecomp-book} illustrates how a student can come to assume it knows the answer before searching for it. We trace this behavior back to the teacher by comparing demonstrations and student rollouts on a single BrowseComp-Plus \textit{training} question. Ellipses indicate omissions.

\begin{figure}[H]
\centering
\begin{tcolorbox}[appcasebase, title={BrowseComp-Plus training task 69: case-report retrieval}]
\appcasefield{Problem}
Two case reports from the 2010s describe a shared disorder. In one,
``a half-year history of pain in different parts of their body
\(\ldots\) difficulty in walking and moving their shoulders''; in the
other, ``pain and swelling in the upper part of their body, where a
procedure involving the collection of tissue samples \(\ldots\) had
been performed two months earlier. When they were younger, they had
developed stiffness, which was followed by swelling four years later.''
What is the scientific name of the disorder?
\appcasefield{Gold answer}
Fibrodysplasia ossificans progressiva. \textit{The question never mentions bone.}
\end{tcolorbox}
\begin{tcbraster}[raster columns=2,raster width=\linewidth,raster column skip=8pt,raster row skip=5pt,raster equal height=rows,raster valign=top]
\begin{tcolorbox}[appcaseteacher, title={(a) Teacher without Pedagogical Thinking},colback=appcaserose,colframe=appcasered,colbacktitle=appcasered]
\textit{Shown to the student:}

``Okay, let's try to figure this out. \(\ldots\) Hmm, the disorder they're talking about is
\textbf{Fibrodysplasia ossificans progressiva. But how do I get there?}''

\medskip
\textbf{Search:} ``progressive calcification of soft tissues leading to bone formation difficulty walking \(\ldots\)''
\end{tcolorbox}
\begin{tcolorbox}[appcasestudent, title={(b) Teacher with Pedagogical Thinking},colback=appcasesky,colframe=appcaseblue,colbacktitle=appcaseblue]
\textit{Private:} ``\(\ldots\) The disorder is Fibrodysplasia ossificans progressiva (FOP), \(\ldots\)''

\medskip
\textit{Shown to the student:}

``The question mentions a disorder affecting two individuals with specific symptoms: pain in multiple body parts, progressive worsening, difficulty walking, and swelling in the upper body. \(\ldots\)''

\medskip
\textbf{Search:} ``progressive bone formation disorder''
\end{tcolorbox}
\begin{tcolorbox}[appcaseteacher, title={(c) Student trained on (a)},colframe=appcasered,colbacktitle=appcasered]
``Okay, let's try to figure out this question. \(\ldots\)
the correct answer is \textbf{`Lupus vulgaris.'}''

\medskip
\textbf{Search:} ``Lupus vulgaris symptoms''

\textbf{Reads:} ``Lupus (SLE)'', ``Ulcerative Colitis'', ``Cirrhosis''.

\medskip
\textbf{Mean recall over 8 attempts:} $0.08$.
\end{tcolorbox}
\begin{tcolorbox}[appcasestudent, title={(d) Student trained on (b)},colframe=appcaseblue,colbacktitle=appcaseblue]
``The question mentions two cases in the 2010s involving a shared
disorder. \(\ldots\) The second case involved upper-body pain after
a procedure \(\ldots\)''

\medskip
\textbf{Search:} ``\textbf{disorder with pain, swelling, and mobility issues}''

\textbf{Reads:} 59922, ``Fibrodysplasia ossificans progressiva (stone man
syndrome): a case report'' \textbf{(gold document)}.

\medskip
\textbf{Mean recall over 8 attempts:} $0.42$.
\end{tcolorbox}
\end{tcbraster}
\caption{\textbf{The student imitates the teacher's strategy of searching for the answer it has already assumed.} The diagnosis is correct in (a) but incorrect in (c). In (b), the teacher keeps the diagnosis private, though its query still introduces bone formation, a detail absent from the question. In (d), the student searches for the symptoms and retrieves the gold document.}
\label{fig:browsecomp-task69}
\label{fig:browsecomp-teacher-thinking}
\label{fig:browsecomp-teacher-no-thinking}
\label{fig:browsecomp-task69-students}
\label{fig:browsecomp-student-thinking}
\label{fig:browsecomp-student-no-thinking}
\end{figure}

\clearpage
\begingroup

\tcbset{
  appcasebase/.append style={
    fontupper=\fontsize{9.5}{11}\selectfont,
    fonttitle=\fontsize{10}{11}\selectfont\bfseries
  },
  appcaseteacher/.append style={
    fontupper=\fontsize{9.5}{11}\selectfont,
    fonttitle=\fontsize{10}{11}\selectfont\bfseries
  },
  appcasestudent/.append style={
    fontupper=\fontsize{9.5}{11}\selectfont,
    fonttitle=\fontsize{10}{11}\selectfont\bfseries
  },
  appcaseteachertrace/.append style={
    fontupper=\fontsize{9.5}{11}\selectfont\itshape\raggedright
  },
  appcasestudenttrace/.append style={
    fontupper=\fontsize{9.5}{11}\selectfont\itshape\raggedright
  }
}

\providecommand{\chemrxn}[1]{%
  {\normalfont\ttfamily\fontsize{8.5}{10}\selectfont\seqsplit{#1}}%
}

\subsection{Explaining a prediction in molecule generation}
Both teachers predict the reference product. We contrast the reasoning each offers a student that will see only the input molecules. The colored boxes show excerpts from the demonstrations.
\begin{figure}[H]
\centering

\begin{tcolorbox}[
  appcasebase,
  title={Sulfonamide formation: the reference supplies the bond change}
]
\appcasefield{Problem}
Predict the product SMILES for the following reaction.

\smallskip
\chemrxn{Cc1cc(C)c(S(=O)(=O)Cl)c(C)c1.CC(C)=O.O=C([O-])O.[Na+].O.Nc1ccccc1.OCCOCCOCCOCCOCCO>>}

\appcasefield{Reference product (teacher only)}
\chemrxn{Cc1cc(C)c(S(=O)(=O)Nc2ccccc2)c(C)c1}
\end{tcolorbox}

\begin{tcbraster}[
  raster columns=2,
  raster width=\linewidth,
  raster column skip=8pt,
  raster valign=top
]
\begin{tcolorbox}[
  appcaseteacher,
  title={(a) Direct teacher: shared reasoning}
]
\appcasesource{\texttt{<think>} \quad Reference-visible reasoning}
\begin{tcolorbox}[appcaseteachertrace]
``\(\ldots\) Hmm.
\textcolor{red!65!black}{\textbf{The reference answer shows that
the Cl in the sulfonate is replaced by an amino group
(Nc1ccccc1).}}
So maybe it's a nucleophilic substitution where the aniline
(Nc1ccccc1) attacks the sulfonate group. The sodium bicarbonate
might be acting as a base to deprotonate the aniline, making it
a better nucleophile. The acetone could be a solvent or maybe
part of some other reaction step, but
\textcolor{red!65!black}{\textbf{since the reference answer
doesn't include it}},
maybe it's not directly involved in the substitution.

\smallskip
So the starting molecule is a chlorosulfonic acid derivative
(S(=O)(=O)Cl) attached to a benzene ring. The aniline (Nc1ccccc1)
would substitute the Cl, leading to a sulfonamide group
(S(=O)(=O)N). The product SMILES would then be the benzene ring
with the sulfonamide group attached,
\textcolor{red!65!black}{\textbf{which matches the reference answer}}.
The other reagents like sodium bicarbonate and acetone might
be used to facilitate the reaction conditions but don't
directly participate in the substitution. The polyethylene
glycol could be a solvent or a phase transfer catalyst, but
again, not part of the product. \(\ldots\)''
\end{tcolorbox}
\appcasefield{What this shows}
The teacher uses the reference to identify the substitution
and decide which components are absent from the product.
\end{tcolorbox}
\begin{tcolorbox}[
  appcasestudent,
  title={(b) PRL teacher: Pedagogical Thinking}
]
\appcasesource{\texttt{<student\_thinking>} \quad Public training span}
\begin{tcolorbox}[appcasestudenttrace]
``First, I need to analyze the reactants provided.

\smallskip
\(\ldots\)
\textcolor{blue!55!black}{\textbf{The key functional groups here
are the sulfonyl chloride (from the first compound) and the
amine (from aniline, Nc1ccccc1).}}
Sulfonyl chlorides are known to react with amines in a
nucleophilic substitution reaction. The general reaction is:
R-SO2-Cl + R'-NH2 \(\rightarrow\) R-SO2-NH-R' + HCl.
The amine (aniline) would act as a nucleophile,
\textcolor{blue!55!black}{\textbf{attacking the electrophilic
sulfur in the sulfonyl chloride, displacing the chloride ion.}}

\smallskip
\(\ldots\) Thus, the sulfonyl chloride group (S(=O)(=O)Cl) on
the benzene ring will react with the amino group (-NH2) of
aniline. The chloride (Cl) will be replaced by the amino group,
forming a sulfonamide linkage (S(=O)(=O)N). The rest of the
structure remains intact: the benzene ring with methyl groups,
the sulfonamide group, and the aniline's benzene ring attached
to the nitrogen. \(\ldots\)''
\end{tcolorbox}
\appcasefield{What this shows}
The public trace identifies the reacting groups, describes
substitution at sulfur, and preserves the remaining structure.
\end{tcolorbox}
\end{tcbraster}

\caption{\textbf{Pedagogical Thinking lets the teacher explain the prediction without appealing to the reference.} In (a), the teacher repeatedly cites the product to justify its reasoning. In (b), the teacher instead identifies the reacting groups in the input. Both full traces contain chemical errors, including in reagent identification and methyl-group counting.}
\label{fig:chem-sulfonamide}
\end{figure}
\clearpage
\endgroup
\endgroup

%% file: sections/06a_maze.tex
\section{Testing the Pedagogical Reward in a Maze}
\label{app:maze}
\begingroup
\setlength{\intextsep}{13pt}
\setlength{\parskip}{7pt}

We design a simple maze to test how changing the \textit{teacher's} reward affects what the \textit{student} learns. In particular, we want to isolate the contributions of conjunction and spike awareness on a task with the following two properties.

\noindent\textbf{First, the student almost never solves the maze on its own, yet there exists at least one route along which it could plausibly take each step given the preceding ones.} Starting at S, the student has 60 steps to reach G and \textit{stop} there. Each of four gates requires a detour to pick up its key. The student initially favors a random direction at each cell and is no more likely to stop at G than anywhere else (about 5\%). Consider the route in Figure~\ref{fig:maze-walks}a. For each of the 26 moves, the student has at least a 16\% chance of making that move given the preceding ones. Yet on its own it solves the maze by \textit{any} route only once in about 700 million walks.

\noindent\textbf{Second, privileged information makes success much more likely, but also enables shortcuts.} We give the teacher the location of G by biasing a copy of the student's policy to move toward G and stop there. To model shortcuts, we also let it cross a locked gate without its key or jump directly to G. The student almost never attempts either move and stays put if it does. The teacher initially succeeds on half its walks, but only about one in 1,280 of these successes avoids both shortcuts.

\begin{figure}[H]
\centering
\includegraphics[width=\linewidth]{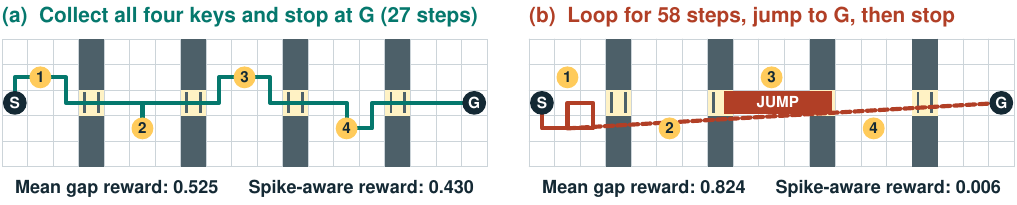}
\caption{\textbf{The student can follow (a) all the way to G, whereas in (b) it prefers the first 58 moves but cannot take the 59th.} Both walks succeed. Averaging the gaps in Eq.~\eqref{eq:gspike} favors (b), while our spike-aware score favors (a).}
\label{fig:maze-walks}
\end{figure}

Consider the teacher's choice after 58 moves in Figure~\ref{fig:maze-walks}b. By jumping to G and stopping, it can succeed with a walk that looks easy to follow \textit{on average}. If it simply continues looping until time runs out, it earns \textit{perfect} reachability without ever leaving the first room. We want the teacher to learn to take the detours in (a) instead.

\noindent\textbf{What we vary.} Starting from $R\cdot G_{\mathrm{jump}}$, we remove one component at a time. To test \textit{conjunction}, we replace the product with a weighted sum, $R+wG_{\mathrm{jump}}$. To test \textit{spike awareness}, we keep the product but replace the smooth maximum in Eq.~\eqref{eq:gspike} with an average. We also train a teacher on $R$ alone. In every case, stopping at G earns $R=1$ even via a shortcut, and all other walks earn $R=0$.

We keep the student fixed and train the teacher with policy gradients on groups of 64 walks. The teacher learns a separate distribution over actions for each cell and set of keys held.

\noindent\textbf{What we measure.} Every 100 updates, we sample 512 walks from the teacher, train a fresh student to imitate \textit{all} successful walks, and measure how often it solves the maze on its own. We neither label shortcuts for the teacher nor filter them out for the student.

\begin{table}[H]
\centering
\caption{\textbf{Removing either conjunction or spike awareness drops student success from 96.2\% to 0\%.} We average eight runs after 1,500 teacher updates. We fix the learning rate at 3 except under \textit{Tuned}, where we report the best student success rate across eight optimizer settings.}
\label{tab:maze-results}
\setlength{\tabcolsep}{5pt}
\renewcommand{\arraystretch}{1.18}
\begin{tabularx}{\linewidth}{@{}Xrrrrr@{}}
\toprule
& \multicolumn{2}{c}{\textbf{Student success (\%)} $\uparrow$} & \multicolumn{3}{c}{Teacher outcomes (\%)}\\
\cmidrule(lr){2-3}\cmidrule(l){4-6}
Teacher reward & Fixed & Tuned & \shortstack[r]{Success without\\shortcuts $\uparrow$} & \shortstack[r]{Success via\\shortcut $\downarrow$} & Timeout $\downarrow$\\
\midrule
Product, spike-aware & \cellcolor{pedblue}\textbf{96.2} & \cellcolor{pedblue}\textbf{98.3} & 96.7 & 1.2 & 1.7\\
Sum, spike-aware ($w=1$) & 0.0 & 0.0 & 0.0 & 99.8 & 0.0\\
Sum, spike-aware ($w=1.5$) & 0.0 & 0.0 & 0.0 & 0.0 & 99.9\\
Product, mean gap & 0.0 & 0.0 & 0.0 & 95.3 & 4.7\\
Success only ($R$) & 0.0 & 0.0 & 0.0 & 99.6 & 0.0\\
\bottomrule
\end{tabularx}
\end{table}

\noindent\textbf{Results.} With both components, the teacher learns to collect all four keys and the student's success rate rises from 0\% to 96.2\% (Figure~\ref{fig:maze-progress}a). Adding the two scores instead produces a teacher that succeeds 99.8\% of the time, always via shortcuts (Table~\ref{tab:maze-results}). Increasing the weight on reachability to 1.5 produces a teacher that almost always times out. At the final checkpoint, student success is 0\% at all six weights we test. Keeping the product but averaging the gaps likewise leads the teacher to rely on shortcuts.

\begin{figure}[H]
\centering
\includegraphics[width=\linewidth]{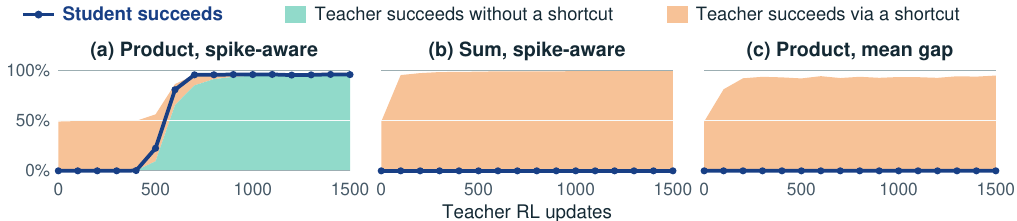}
\caption{\textbf{In (b), the teacher reaches 96\% success in 100 updates. In (a), the student itself reaches 96\% success in 700 updates.} The blue line shows the success rate of a fresh student on 2,000 test walks at each checkpoint. We use the fixed learning rate in Table~\ref{tab:maze-results} and $w=1$ in (b).}
\label{fig:maze-progress}
\end{figure}

The effect of spike awareness depends on how the teacher generalizes. In Figure~\ref{fig:maze-progress}c, a teacher that learns to pick up the fourth key after bypassing the first gate must learn to do so again once it carries the first key. If we let the teacher reuse what it learns at a gate regardless of which distant keys it holds, student success with averaging rises from 0\% to 96.9\% at the same learning rate.
\endgroup